\pdfoutput=1
\documentclass[runningheads]{llncs}

\usepackage{accv}

\usepackage{accvabbrv}

\usepackage{graphicx}
\usepackage{booktabs}
\usepackage{algorithm}
\usepackage{algorithmic}
\usepackage{rotating}
\usepackage{multirow}
\usepackage{makecell}
\usepackage{colortbl}
\usepackage{collcell}

\usepackage[accsupp]{axessibility}  %

\usepackage{hyperref}

\usepackage{orcidlink}

\begin{document}

\title{Feature Suppression for Black-Box Vanishing Adversarial Attack in Object Detection} 

\titlerunning{Feature Suppression for Black-Box Vanishing Adversarial Attack}

\author{Alexis Winter\orcidlink{0009-0000-3006-525X} \and
Romaric Audigier\orcidlink{0000-0002-4757-2052} \and
Angelique Loesch\orcidlink{0000-0001-5427-3010} \and
Bertrand Luvison\orcidlink{0000-0003-2475-3712}}

\authorrunning{A.~Winter et al.}

\institute{Universit{\'e} Paris-Saclay, CEA, List, F-91191, Palaiseau, France\\
\email{alexis.winter@cea.fr}}

\maketitle

\begin{abstract}
  Although deployed in real-world systems, object detection architectures remain vulnerable to adversarial examples. In black-box settings, attack transferability is generally limited when transferring across different network architectures. Although adversarial transferability is investigated for untargeted degradation or targeted misclassification, vanishing attacks that erase all detections remain understudied. Generating these attacks is difficult due to the architectural diversity of task heads. In this paper, we propose Feature Suppression for Vanishing (FS-V), a head-agnostic attack that forces detection disappearance on unseen victim models. Instead of optimizing head-level losses, FS-V minimizes intermediate backbone activations to suppress the shared feature representation space, avoiding task head overfitting.  Through evaluations on MS COCO, we show that FS-V improves black-box transferability, especially in cross-architecture settings, compared to head-centric attacks. As a byproduct, we show that backbone-level feature activation suppression is task-head-independent, achieving vanishing when separately applied to instance segmentation, panoptic segmentation, and human pose estimation without task-specific heads. Code is available at \url{https://github.com/CEA-LIST/FS-V}.
\end{abstract}

\begin{figure}[t]
    \centering
    \includegraphics[width=\linewidth]{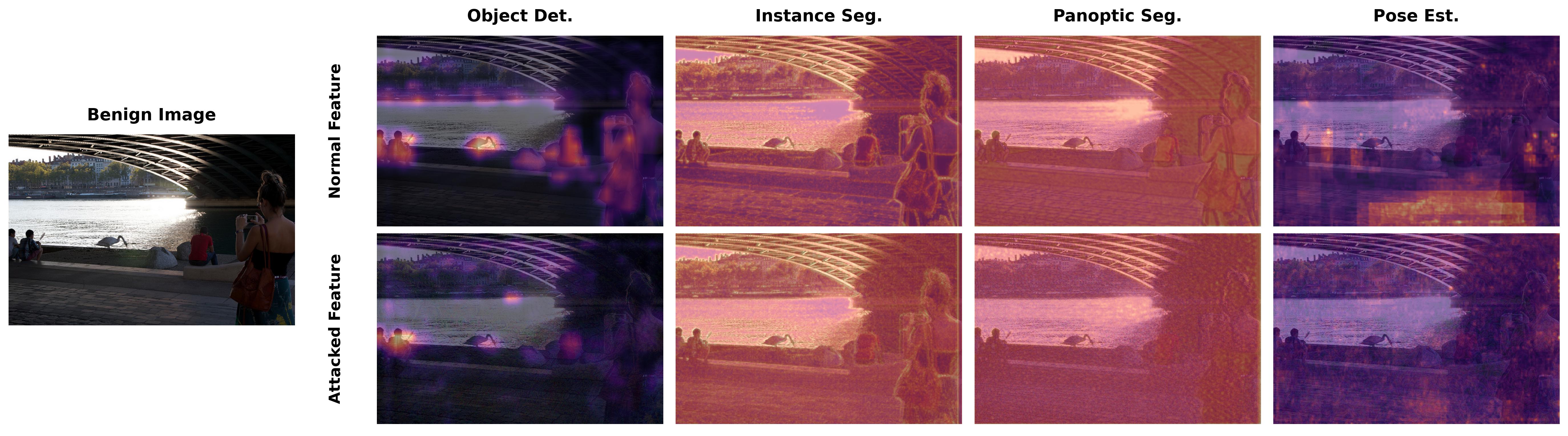}
    \caption{\textbf{Qualitative Feature Map Suppression Across Tasks.} Visual analysis of intermediate backbone activations under FS-V. Column 1 shows the benign input image. Columns 2 to 5 present Object Detection using Faster R-CNN, Instance Segmentation using Mask2Former, Panoptic Segmentation using Panoptic FPN, and Human Pose Estimation using DEKR respectively. Row 1 displays the benign feature maps showing semantic activation overlays. Row 2 displays the corresponding adversarial feature maps showing suppression of activations under attack. For the segmentation tasks, this suppression of foreground activations makes the feature maps look faded.}
    \label{fig:visual_abstract}
\end{figure}

\section{Introduction}
\label{sec:intro}

Deep learning models can be deceived by adversarial examples, which are inputs modified with imperceptible perturbations~\cite{goodfellow}. These perturbations can disrupt different neural networks than the one they were optimized on, a property known as adversarial transferability. Since the parameters and architecture of real-world systems are inaccessible, this transferability represents a threat. Analyzing adversarial transferability is therefore necessary to evaluate and mitigate these vulnerabilities.

While adversarial transferability is extensively studied in image classification~\cite{dong2018boosting, xie2019improving, Lin2020Nesterov, wang2021admix}, it receives less attention in object detection due to the structural complexity of detection architectures~\cite{faster-r-cnn, yolov3, DETR, dino}. Object detectors integrate features across scales rather than outputting a single label~\cite{FirstSurvey, BestSurvey}, and perturbations transfer poorly across different architectures~\cite{winter2026benchmarking, zhang2023transferable, ming2024boosting}, leaving vanishing attacks understudied. Vanishing is inherently a targeted objective because it seeks to force a specific outcome of complete object deletion. This represents a realistic threat vector where an attacker can evade security systems by making objects disappear controllably. However, generating vanishing attacks is difficult because it requires a constrained optimization to guide the perturbation toward this objective. In contrast, untargeted attacks simply maximize loss to disrupt predictions, resulting in unpredictable outputs that are easier to achieve. Because different models deploy diverse head layouts, standard head-centric targeted attacks overfit to the surrogate configuration, leading to limited transferability on unseen detectors.

While prediction-level attacks optimize perturbations on final outputs in white-box settings~\cite{TOG, AFOG, zhou2025numbod}, transferable detector research has investigated surrogate ensembles~\cite{EBAD}, patch-based attacks~\cite{T-SEA}, context-aware objectives~\cite{caa, cai2022zero}, and feature distortion~\cite{OSFD}. However, existing transferable methods focus on untargeted degradation or label swapping rather than vanishing. Head-centric targeted losses overfit specific detector heads, while feature-distortion attacks like OSFD scatter activations without enforcing null predictions. Consequently, targeted vanishing across diverse black-box detector heads remains understudied, limited either by head-overfitting or by a lack of outcome control.

To address the limitations of prediction-level and untargeted attacks, we propose Feature Suppression for Vanishing (FS-V). Our motivation is to design a feature-level attack that remains transferable across different architectures while enforcing a vanishing outcome. By shifting the optimization from task heads to backbone representations, FS-V minimizes intermediate feature activations to suppress the representation maps before they reach the task heads. This backbone-level suppression, illustrated in Fig.~\ref{fig:visual_abstract}, enables the attack to deceive task heads, improving black-box transferability, particularly in cross-architecture transfers between convolutional neural networks and vision transformers.

Our contributions are summarized as follows:
\begin{itemize}
    \item \textbf{Targeted Feature Attack:} We propose Feature Suppression for Vanishing (FS-V), a targeted feature-level attack that optimizes perturbations to force object disappearance on unseen models. Through evaluations on MS COCO, we show that FS-V outperforms existing vanishing attacks in black-box transferability, particularly when transferring across convolutional and transformer-based architectures.
    \item \textbf{Task-Head-Independent Suppression:} We show that our targeted suppression objective is not restricted to object detection. By targeting backbone features rather than task heads, the same formulation is directly applicable within other tasks, suppressing predictions in instance segmentation, panoptic segmentation, and human pose estimation without task-specific loss functions.
    \item \textbf{Backbone Profiling:} We analyze transfer across backbones, observing that hierarchical Vision Transformers yield transferable perturbations, and note that larger surrogate capacity can coincide with reduced transferability.
\end{itemize}

Code is available at \url{https://github.com/CEA-LIST/FS-V}.

\section{Related Work}
\label{sec:related}

\subsection{Adversarial Attacks on Black-Box Object Detectors}

In well-studied attacks on black-box image classifiers, transferable attacks include gradient stabilization methods such as MIM~\cite{dong2018boosting} and NIM~\cite{Lin2020Nesterov}, which use momentum to escape surrogate-specific local optima, and feature-based attacks such as FDA~\cite{ganeshan2019fda}, FIA~\cite{wang2021feature}, and NAA~\cite{zhang2022improving}, which target intermediate layer activations to exploit architectural commonalities across models.

Attacking detectors is harder due to their architectural diversity and the necessity to jointly predict object locations and categories. Most existing methods operate in white-box settings. DAG~\cite{DAG} and R-AP~\cite{R-AP} exploit the region proposal network, restricting their applicability to two-stage detectors. TOG~\cite{TOG}, AFOG~\cite{AFOG}, and ADC~\cite{ADC} are multi-mode attacks that can be configured for vanishing, fabrication, or mislabeling, but optimize perturbations against final prediction outputs, requiring full model access throughout optimization and restricting them to white-box settings. Recent attacks like Numbod~\cite{zhou2025numbod} similarly optimize against final outputs in a white-box setting. OSFD~\cite{OSFD} targets intermediate backbone features to improve cross-architecture transferability; however, its objective maximizes unconstrained feature variance for untargeted degradation, scattering activations rather than suppressing them toward a null detection output.

Several works specifically target object vanishing. LGP~\cite{LGP} adapts perturbations to local object regions to improve white-box vanishing. Evaporate~\cite{Evaporate} combines Genetic Algorithm and Particle Swarm Optimization to target both region-based and regression-based detectors. Physical vanishing attacks including T-SEA~\cite{T-SEA}, Adversarial T-shirt~\cite{AdvTshirt}, and FB Invisible Cloak~\cite{FbInvCloak} craft printable patches for real-world evasion, corresponding to a distinct physical threat model. U-DOS~\cite{U-DOS} optimizes a single universal perturbation across a dataset rather than image-specific ones, though universal perturbations are known to transfer poorly in object detection~\cite{winter2026benchmarking}.

\subsection{Targeted Transferable Attacks}

Targeted transferable attacks on object detectors manipulate object semantics to achieve a specific adversarial outcome. Current methods optimize losses computed on the detector heads of the surrogate model. Pick-Object~\cite{nezami2021pick} optimizes perturbations against classification heads to change the predicted class of specific object instances. ZQA~\cite{cai2022zero} manipulates background context representations surrounding the target objects. EBAD~\cite{EBAD} balances loss contributions across surrogate detectors, while CAA~\cite{caa} utilizes context-aware losses on proposal relationships to regularize gradients. When transferring to an unseen victim model with a different head structure, these head-centric perturbations fail to generalize, leading to limited transferability. This head-overfitting bottleneck motivates our approach, which shifts the optimization from task heads to backbone representations to deceive black-box models. 

Although adversarial transferability is explored in panoptic segmentation and pose estimation, existing methods rely on white-box optimization or task-specific losses~\cite{lu2020enhancing, feng2024enhancing}. In contrast, we do not attempt direct cross-task transfer. Instead, we bypass task heads entirely and leverage backbone feature suppression for task-head-independent transfer within each task without task-specific modifications to the attack.

\section{Methodology}
\label{sec:method}

\subsection{Transferable Vanishing Attack}

Let $x \in \mathbb{R}^{C \times H \times W}$ represent a benign image, and let $f(x) = h(g(x))$ define an object detector, where $g(\cdot)$ represents the feature-extracting backbone stages and $h(\cdot)$ represents the task head. The detector output consists of predicted classes with associated confidence scores, and predicted bounding box coordinates, above a detection threshold $\tau$. An attacker seeks to generate an adversarial image $x_{\text{adv}} = x + \delta$ under an $\ell_\infty$-norm constraint $\|\delta\|_\infty \le \epsilon$ with a perturbation budget $\epsilon$, where the perturbation $\delta$ is optimized on a surrogate model $f_{\text{surr}}(x) = h_{\text{surr}}(g_{\text{surr}}(x))$. In a black-box setting, the adversarial image is evaluated on an unseen target detector $f_{\text{target}}(x) = h_{\text{target}}(g_{\text{target}}(x))$, where both the backbone $g_{\text{target}}(\cdot)$ and the head $h_{\text{target}}(\cdot)$ are inaccessible to the attacker.

The objective of a vanishing attack is to enforce null detections on the target detector:
\begin{equation}
    f_{\text{target}}(x_{\text{adv}}) = \emptyset
\end{equation}
where $\emptyset$ denotes an empty set of predicted objects above threshold $\tau$. This threat model differs from untargeted degradation, which maximizes prediction loss to induce arbitrary failures like class label swaps or coordinate shifts. In contrast, vanishing enforces a directed outcome of object disappearance.

Standard vanishing methods optimize the perturbation directly against the task heads of a surrogate model to target null detections:
\begin{equation}
    \min_{\|\delta\|_\infty \le \epsilon} \mathcal{L}_{\text{task}}\left(h_{\text{surr}}(g_{\text{surr}}(x + \delta)), \emptyset\right)
\end{equation}
where $\mathcal{L}_{\text{task}}$ denotes the task loss of the surrogate detector, comprising classification and bounding box regression objectives. Because separate object detectors deploy diverse task head layouts $h(\cdot)$, optimizing $\mathcal{L}_{\text{task}}$ directly on the surrogate heads causes the adversarial gradients to overfit to the surrogate's head configuration. When transferring to an unseen victim model with a different head structure, these head-centric perturbations fail to generalize, leading to limited transferability. This head-overfitting bottleneck motivates our approach which shifts the optimization from task heads to backbone representations to deceive task heads indirectly.

\subsection{Feature Suppression for Vanishing}
\label{sec:vanishing_objective}
\begin{figure}[t]
    \centering
    \includegraphics[width=0.7\linewidth]{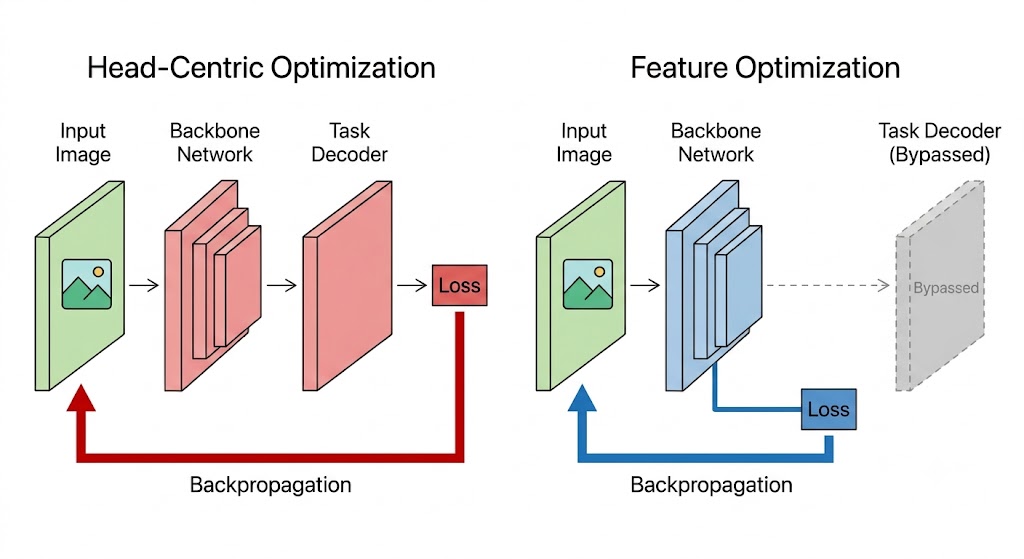}
    \caption{\textbf{Optimization Pipeline Comparison.} Left: Head-Centric Optimization. The adversarial loss is computed on the final prediction outputs of the task heads causing the perturbation to overfit to the surrogate head configuration. Right: Feature Optimization. The suppression loss is computed directly on intermediate backbone activations, gradients propagate only through the backbone, avoiding head-centric overfitting.}
    \label{fig:optimization_pipeline}
\end{figure}

To enforce complete object disappearance across diverse architectures without relying on task heads, FS-V targets intermediate backbone representations. Instead of optimizing prediction-level losses on surrogate heads, our objective is to suppress backbone feature activations directly, as illustrated in Fig.~\ref{fig:optimization_pipeline}, preventing task heads from generating candidate proposals.

Specifically, let $G_i(x_{\text{adv}})$ represent the intermediate feature map output at stage $i$ of the surrogate backbone. FS-V optimizes the perturbation by solving the following constrained minimization problem:
\begin{equation}
    \min_{\|\delta\|_\infty \le \epsilon} \mathcal{L}_{\text{feat}}(x + \delta) = \min_{\|\delta\|_\infty \le \epsilon} \frac{1}{|\mathcal{S}|} \sum_{i \in \mathcal{S}} \text{MSE}\left(G_i(x + \delta), \mathbf{0}\right)
\end{equation}
where $\text{MSE}(\cdot, \mathbf{0})$ denotes the mean squared error with respect to a zero tensor $\mathbf{0}$ of matching dimensions, and $\mathcal{S}$ represents the set of all backbone stages in the surrogate model. By minimizing $\mathcal{L}_{\text{feat}}(x_{\text{adv}})$, we suppress intermediate feature activations, pushing backbone activations to zero. Pushing features to zero deprives the task heads of the foreground semantic signals required to generate object proposals or confidence scores, forcing vanishing rather than erratic outcomes. This direct minimization of backbone activations contrasts with feature-space attacks such as FDA~\cite{ganeshan2019fda} or FIA~\cite{wang2021feature}, which seek to maximize feature disruption relative to the benign image. While maximizing feature perturbations degrades predictions, it can introduce spurious activations that trigger false detections.

To prevent overfitting to the surrogate model's backbone configuration, we follow standard practice in transfer-based attacks to stabilize gradients and improve generalizability~\cite{dong2018boosting, xie2019improving}. Specifically, we integrate the feature minimization loss with momentum-based gradient updates~\cite{dong2018boosting} and stochastically apply a suite of input transformations during optimization. At each iteration $t$, we pass the perturbed input through a transformation pipeline $T(\cdot)$ that stochastically applies random axis rotation, adaptive random resizing with padding, and random horizontal flipping. The gradient of the feature minimization loss is computed as:
\begin{equation}
    g_{t} = \nabla_{x_{\text{adv}}^t} \mathcal{L}_{\text{feat}}(T(x_{\text{adv}}^t))
\end{equation}
Following momentum-based optimization protocols~\cite{dong2018boosting}, we update the accumulated gradient vector $m_{t+1}$ with a decay factor $\mu \in [0, 1]$:
\begin{equation}
    m_{t+1} = \mu \cdot m_t + \frac{g_t}{\|g_t\|_1}
\end{equation}
where $\|\cdot\|_1$ is the normalization term. The perturbed input is updated using step size $\alpha > 0$:
\begin{equation}
    x_{\text{adv}}^{t+1} = \text{Clip}_{x, \epsilon}\left( x_{\text{adv}}^t - \alpha \cdot \text{sign}(m_{t+1}) \right)
\end{equation}
where $\text{Clip}_{x, \epsilon}(\cdot)$ constrains the perturbation to the $\ell_\infty$-ball of radius $\epsilon$ centered at $x$. This combined optimization ensures that the perturbations transfer effectively. Refer to Appendix~\ref{sec:app_algo} for the optimization pseudo-code.

\section{Experimental Setup}
\label{sec:setup}

\subsection{Dataset and Evaluation Protocol}

We evaluate FS-V and prediction-level attacks on the MS COCO 2017 validation dataset~\cite{COCO}, which contains 5,000 images with annotations across object detection, instance segmentation, panoptic segmentation, and human pose estimation. To verify generalization beyond MS COCO, we evaluate outbound transferability on the Pascal VOC dataset in Appendix~\ref{sec:app_voc}. To evaluate the vanishing objective, we select recall-based metrics that measure prediction disappearance. For object detection, we select mean Average Recall ($mAR$) with a maximum of 1,000 detections. Although mean Average Precision ($mAP$) is standard, $mAR$ aligns better with vanishing by directly measuring the recall of ground-truth objects. We select mean Average Recall of the predicted mask ($mAR_{\text{mask}}$) for instance segmentation, and keypoint Average Recall ($AR$) for human pose estimation. 

For panoptic segmentation, we use Recognition Quality, denoted as $RQ$, which represents the detection F1-score of predicted segments. Formally, let $TP$ be the set of correctly matched segments having an Intersection-over-Union greater than $0.5$ with a ground-truth segment. Let $FP$ and $FN$ represent the false positive and false negative segments respectively. The Recognition Quality is defined as:
\begin{equation}
    RQ = \frac{|TP|}{|TP| + \frac{1}{2}|FP| + \frac{1}{2}|FN|}
\end{equation}
Note that $RQ$ is an instance-level metric computed independently for each semantic class based on segment matching. We present an extended sensitivity analysis across small, medium, and large object scales in Appendix~\ref{sec:app_scale}.

\subsection{Victim Model Suite}

To simulate a black-box environment, we compile a suite of victim models spanning object detection, instance segmentation, panoptic segmentation, and human pose estimation. All models are pre-trained on MS COCO and sourced from the OpenMMLab ecosystem, specifically \texttt{mmdetection}~\cite{mmdetection} and \texttt{mmpose}~\cite{mmpose2020}.

For object detection, we select ten victim models to evaluate transferability across all combinations of surrogate and target configurations: Faster R-CNN~\cite{faster-r-cnn} with a ResNet-50~\cite{resnet} (R50) backbone, ConvNeXt~\cite{liu2022convnet} with a ConvNeXt-B (Conv-B) backbone, FCOS~\cite{Fcos} with an R50 backbone, Sparse R-CNN~\cite{Sparser-cnn} with a ResNet-101 (R101) backbone, YOLOv3~\cite{yolov3} with a DarkNet-53 (DN53) backbone, YOLOX~\cite{YOLOX} with a CSPNet-L (CSP-L) backbone, DETR~\cite{DETR} with an R50 backbone, DINO~\cite{dino} with a Swin-L~\cite{swin} backbone, Mask R-CNN~\cite{maskrcnn} with a Swin-B backbone, and ViTDet~\cite{li2022exploring} with a ViT-B backbone. 

To evaluate task-head-independent transfer, target models include: Mask2Former~\cite{cheng2022masked}, Cascade R-CNN~\cite{cai2019cascade}, and QueryInst~\cite{fang2021instances} for instance segmentation; Panoptic FPN~\cite{panopticfpn}, MaskFormer~\cite{cheng2021per}, and Mask2Former~\cite{cheng2022masked} for panoptic segmentation; and DEKR~\cite{geng2021bottom}, ViTPose~\cite{xu2022vitpose}, HRNetPose~\cite{sun2019deep}, RTMPose~\cite{rtmpose}, CID~\cite{wang2022contextual}, RTMO~\cite{lu2024rtmo}, and YOLOX-Pose~\cite{maji2022yolo} for pose estimation.

\subsection{Baselines and Control Strategy}

We benchmark FS-V against four well-known attacks: TOG-V~\cite{TOG}, AFOG-V~\cite{AFOG}, EBAD-V, which is modified from EBAD~\cite{EBAD}, and LGP~\cite{LGP}. We exclude Evaporate~\cite{Evaporate} and ADC~\cite{ADC} because they lack public code. Other attacks are excluded because their distinct threat models prevent direct comparison: patch-based methods like T-SEA~\cite{T-SEA} are restricted to localized physical patches, and universal attacks like U-DOS~\cite{U-DOS} optimize image-independent perturbations, making them incompatible with our image-specific, $\ell_\infty$-bounded digital setting.

To establish a fair comparison, we adapt EBAD~\cite{EBAD} into a vanishing variant (EBAD-V) by modifying its loss to jointly minimize objectness and classification confidence scores across surrogate detectors. Following standard practice for black-box transfer, we integrate the momentum iterative method~\cite{dong2018boosting} and input diversity transformations~\cite{xie2019improving} into all evaluated baselines as described in Section~\ref{sec:method}. Prediction-level attacks like TOG-V and AFOG-V are excluded from the task-head-independent evaluations in Table~\ref{tab:task_agnostic_transfer_matrix}. Because their optimization objectives are hardcoded to head-centric detection outputs (like bounding boxes and objectness scores), they are incompatible with other dense prediction tasks. Additionally, we cannot simply adapt OSFD~\cite{OSFD} for the vanishing threat model. OSFD utilizes an optimization pipeline where the input transformations and loss are tailored to amplify vicinal representations, generating numerous interfering bounding boxes. Therefore, it cannot be adapted simply by transposing the objective loss.

\subsection{Implementation Details}

Adversarial optimization follows standard transfer attack configurations. The perturbation budget is set to $\epsilon = 16$ under the $\ell_\infty$-norm constraint, cited from standard protocols~\cite{dong2018boosting, wang2021feature, zhang2022improving}, and we also evaluate at $\epsilon = 8$. The optimization runs for $K = 50$ iterations with a step size of $\alpha = 1.0$ and a momentum decay factor of $\mu = 1.0$. For input transformations, the random axis rotation has a maximum angle of $\theta = 10^\circ$, the adaptive resizing factor is sampled from $[0.85, 0.98]$ with horizontal padding, and horizontal flipping is stochastically applied with a probability of $0.5$. Refer to Appendix~\ref{sec:app_ablation} for an ablation study on momentum and stochastic transformations. We present sensitivity analyses regarding the number of iterations and perturbation budget in Appendix~\ref{sec:app_sensitivity}, intermediate backbone layers in Appendix~\ref{sec:app_layer}, and perceptual quality metrics in Appendix~\ref{sec:app_perceptual}.

\begin{table*}[t]
\centering
\scriptsize
\setlength{\tabcolsep}{3.0pt}
\resizebox{\textwidth}{!}{%
\begin{tabular}{llccccccccccl}
\toprule
\textbf{Target Model} & & \rotatebox{90}{F-RCNN} & \rotatebox{90}{M-RCNN} & \rotatebox{90}{FCOS} & \rotatebox{90}{Sparse R-CNN} & \rotatebox{90}{YOLOv3} & \rotatebox{90}{YOLOX} & \rotatebox{90}{DETR} & \rotatebox{90}{DINO} & \rotatebox{90}{M-RCNN} & \rotatebox{90}{M-RCNN} & \textbf{Black-Box} \\
\textbf{Backbone} & & \rotatebox{90}{R50} & \rotatebox{90}{Conv-B} & \rotatebox{90}{R50} & \rotatebox{90}{R101} & \rotatebox{90}{DN53} & \rotatebox{90}{CSP-L} & \rotatebox{90}{R50} & \rotatebox{90}{Swin-L} & \rotatebox{90}{Swin-B} & \rotatebox{90}{ViT-B} & \textbf{Mean} \\
\midrule
\rowcolor{gray!12} \textbf{Clean Performance} & & 51.7 & 59.0 & 60.1 & 61.7 & 43.0 & 62.4 & 56.1 & 77.0 & 59.2 & 63.2 & - \\
\midrule
\textbf{Surrogate Model} & \textbf{Attack} \\
\midrule
\multirow{5}{*}{\textbf{Faster R-CNN}} & \textbf{FS-V (Ours)} & \cellcolor{gray!20}13.7 & \underline{33.3} & 27.3 & 27.9 & \textbf{20.7} & 45.1 & 23.3 & \textbf{65.9} & 28.3 & \textbf{35.9} & 34.2 \\
 & TOG-V & \textbf{\cellcolor{gray!20}0.9} & \textbf{23.9} & \underline{21.5} & \underline{23.9} & \underline{27.6} & \textbf{40.2} & \underline{11.8} & \textbf{65.9} & \textbf{27.2} & \underline{39.2} & \textbf{31.2} \\
 & AFOG-V & \textbf{\cellcolor{gray!20}0.9} & \textbf{23.9} & \textbf{20.7} & \textbf{23.8} & 28.5 & \underline{40.9} & \textbf{11.2} & \underline{66.8} & \underline{27.6} & 41.3 & \underline{31.6} \\
 & EBAD-V & \underline{\cellcolor{gray!20}3.2} & 38.9 & 35.8 & 36.0 & 33.6 & 49.5 & 19.0 & 69.7 & 40.9 & 49.5 & 41.4 \\
 & LGP & \cellcolor{gray!20}30.4 & 44.2 & 43.7 & 44.1 & 32.3 & 51.5 & 38.9 & 69.6 & 44.6 & 51.7 & 46.7 \\
\midrule
\multirow{5}{*}{\textbf{YOLOv3}} & \textbf{FS-V (Ours)} & \textbf{12.9} & \textbf{23.2} & \textbf{25.8} & \textbf{26.9} & \cellcolor{gray!20}12.4 & \textbf{39.8} & \textbf{22.8} & \textbf{63.6} & \textbf{20.0} & \textbf{35.8} & \textbf{30.1} \\
 & TOG-V & \underline{25.2} & \underline{31.6} & \underline{36.7} & \underline{37.3} & \textbf{\cellcolor{gray!20}0.2} & \underline{42.8} & \underline{32.7} & \underline{66.8} & \underline{33.5} & \underline{42.9} & \underline{38.8} \\
 & AFOG-V & 26.8 & 32.9 & 37.9 & 39.0 & \textbf{\cellcolor{gray!20}0.2} & 43.8 & 34.3 & 67.4 & 35.5 & 44.4 & 40.2 \\
 & EBAD-V & 34.9 & 44.3 & 47.2 & 47.4 & \underline{\cellcolor{gray!20}1.8} & 51.5 & 42.0 & 70.3 & 44.7 & 51.9 & 48.2 \\
 & LGP & 35.3 & 44.3 & 44.9 & 45.1 & \cellcolor{gray!20}31.4 & 49.9 & 40.9 & 68.2 & 44.3 & 53.7 & 47.4 \\
\midrule
\multirow{5}{*}{\textbf{DETR}} & \textbf{FS-V (Ours)} & \textbf{8.6} & \textbf{23.2} & \textbf{20.4} & \textbf{22.2} & \textbf{16.4} & \textbf{39.2} & \cellcolor{gray!20}15.8 & \textbf{65.0} & \textbf{23.5} & \textbf{34.5} & \textbf{28.1} \\
 & TOG-V & \underline{17.3} & \underline{33.8} & \underline{35.7} & \underline{34.1} & \underline{31.7} & \underline{46.0} & \cellcolor{gray!20}9.8 & \underline{67.3} & \underline{36.3} & \underline{45.5} & \underline{38.6} \\
 & AFOG-V & 17.6 & 34.8 & 36.7 & 34.5 & 32.2 & 46.9 & \underline{\cellcolor{gray!20}9.1} & 68.1 & 37.5 & 47.4 & 39.5 \\
 & EBAD-V & 23.3 & 46.4 & 45.6 & 43.7 & 36.3 & 53.5 & \textbf{\cellcolor{gray!20}9.0} & 71.4 & 46.8 & 54.1 & 46.8 \\
 & LGP & 35.9 & 47.5 & 47.8 & 48.0 & 34.7 & 53.7 & \cellcolor{gray!20}41.7 & 71.5 & 47.6 & 54.4 & 49.0 \\
\midrule
\multirow{5}{*}{\textbf{Mask R-CNN (Swin)}} & \textbf{FS-V (Ours)} & 18.8 & 21.3 & \textbf{21.7} & \textbf{20.0} & \textbf{18.8} & \textbf{30.9} & \textbf{15.5} & \textbf{53.0} & \cellcolor{gray!20}15.5 & \textbf{27.5} & \textbf{25.3} \\
 & TOG-V & \textbf{14.3} & \textbf{10.6} & \underline{28.0} & \underline{28.5} & \underline{21.7} & \underline{31.5} & \underline{23.1} & \underline{58.1} & \textbf{\cellcolor{gray!20}0.4} & \underline{27.9} & \underline{27.1} \\
 & AFOG-V & \underline{15.1} & \underline{10.7} & 29.1 & 29.6 & 23.3 & 33.5 & 24.4 & 58.8 & \textbf{\cellcolor{gray!20}0.4} & 30.2 & 28.3 \\
 & EBAD-V & 33.9 & 38.5 & 47.2 & 47.2 & 34.7 & 51.2 & 41.7 & 68.0 & \underline{\cellcolor{gray!20}9.0} & 50.6 & 45.9 \\
 & LGP & 37.5 & 46.3 & 48.1 & 48.4 & 34.7 & 52.0 & 42.9 & 70.0 & \cellcolor{gray!20}44.0 & 52.7 & 48.1 \\
\bottomrule
\end{tabular}%
}
\caption{\textbf{Black-Box Transferability for Vanishing Attacks on Object Detection ($mAR$)}. Values represent target performance under attack (lower percentages denote more successful attacks). The diagonal shaded cells represent white-box settings. We show the black-box transfer mean (excluding the white-box diagonal) for each attack.}
\label{tab:vanishing_transfer_matrix}
\end{table*}

\section{Results and Analysis}
\label{sec:results}

\subsection{Single-Surrogate Transferability Matrix}

We evaluate the black-box transferability of FS-V against well-known prediction-level attacks within the object detection task. The empirical results are summarized in Table~\ref{tab:vanishing_transfer_matrix}, where we report the target model mean Average Recall under attack and compile the average black-box transfer performance in the final column. The empirical results expose a clear trade-off between white-box optimization and black-box transferability. In white-box settings, represented by the diagonal shaded cells, prediction-level attacks such as TOG-V and AFOG-V achieve superior vanishing performance compared to FS-V. For instance, on the Faster R-CNN surrogate, TOG-V and AFOG-V degrade the white-box target to 0.9\% recall, whereas FS-V only reduces it to 13.7\%. Similarly, on the YOLOv3 surrogate, TOG-V and AFOG-V achieve near-complete vanishing at 0.2\%, while FS-V achieves 12.4\%. This disparity occurs because prediction-level attacks leverage direct access to the exact classification heads and proposal mechanisms of the surrogate, allowing them to optimize the perturbation directly against final predictions. While TOG-V and AFOG-V achieve strong vanishing performance in white-box settings, they suffer from head overfitting in black-box settings. Conversely, EBAD-V and LGP show reduced performance in both settings due to their specific attack mechanisms. EBAD-V overfits to surrogate proposal distributions, which limits its generalizability. Similarly, LGP's precise coordinate-based proposal tracking combines poorly with input diversity transformations: the stochastic transformations shift object locations at each iteration, disrupting the optimization even in white-box settings.

Conversely, our proposed feature-level suppression attack achieves superior black-box transferability across different detector families. When transferring from the convolutional YOLOv3 surrogate, FS-V yields a black-box mAR of 30.1\% compared to 38.8\% for TOG-V and 40.2\% for AFOG-V. Similarly, when using the Swin-based Mask R-CNN surrogate, FS-V achieves a black-box mAR of 25.3\% compared to 27.1\% for TOG-V. In contrast, prediction-level attacks only show competitive transfer performance when using Faster R-CNN as a surrogate. We assume this to be a head-specific behavior, where prediction-level attacks seem to be more efficient with this standard anchor-based head configuration. This assumption would also explain the smaller transfer performance gap between FS-V and prediction-level attacks when using Mask R-CNN as a surrogate.

The transferability advantage of FS-V over prediction-level attacks is prominent when evaluating cross-architecture transfer to full Vision Transformers backbones. While the DETR surrogate uses a convolutional ResNet-50 backbone, target models like DINO and Mask R-CNN target variants utilize Vision Transformer backbones such as Swin-L, Swin-B, and ViT-B. When transferring perturbations generated on the convolutional YOLOv3 surrogate to the Swin-L backbone of DINO, FS-V degrades target performance to 63.6\% compared to 66.8\% for TOG-V. When transferring from the DETR surrogate to the Swin-B and ViT-B backbones of Mask R-CNN target variants, FS-V degrades performance to 23.5\% and 34.5\% respectively, outperforming TOG-V by 12.8 and 11.0 percentage points. Furthermore, when transferring from the Swin-based Mask R-CNN surrogate to CNN-based targets like FCOS, FS-V degrades performance to 21.7\% compared to 28.0\% for TOG-V. These results indicate that targeting intermediate backbone representations partially bypasses the structural differences between convolutional layers and self-attention blocks, allowing cross-architecture transfer between CNN and Vision Transformer.

\begin{table*}[t]
\centering
\scriptsize
\setlength{\tabcolsep}{3.0pt}
\resizebox{\textwidth}{!}{%
\begin{tabular}{llccccccccccl}
\toprule
\textbf{Target Model} & & \rotatebox{90}{F-RCNN} & \rotatebox{90}{M-RCNN} & \rotatebox{90}{FCOS} & \rotatebox{90}{Sparse R-CNN} & \rotatebox{90}{YOLOv3} & \rotatebox{90}{YOLOX} & \rotatebox{90}{DETR} & \rotatebox{90}{DINO} & \rotatebox{90}{M-RCNN} & \rotatebox{90}{M-RCNN} & \textbf{Black-Box} \\
\textbf{Backbone} & & \rotatebox{90}{R50} & \rotatebox{90}{Conv-B} & \rotatebox{90}{R50} & \rotatebox{90}{R101} & \rotatebox{90}{DN53} & \rotatebox{90}{CSP-L} & \rotatebox{90}{R50} & \rotatebox{90}{Swin-L} & \rotatebox{90}{Swin-B} & \rotatebox{90}{ViT-B} & \textbf{Mean} \\
\midrule
\rowcolor{gray!12} \textbf{Clean Performance} & & 51.7 & 59.0 & 60.1 & 61.7 & 43.0 & 62.4 & 56.1 & 77.0 & 59.2 & 63.2 & - \\
\midrule
\textbf{Surrogate Model} & \textbf{Backbone} \\
\midrule
\textbf{Faster R-CNN} & {R50} & \cellcolor{gray!20}13.7 & 33.3 & 27.3 & 27.9 & 20.7 & 45.1 & 23.3 & 65.9 & 28.3 & 35.9 & 34.2 \\
\textbf{ConvNeXt} & {Conv-B} & 19.9 & \textbf{\cellcolor{gray!20}15.2} & 32.3 & 28.6 & 23.2 & 40.5 & 25.3 & 62.5 & 23.8 & 33.6 & 32.2 \\
\textbf{FCOS} & {R50} & 20.4 & 38.0 & \cellcolor{gray!20}31.2 & 33.5 & 23.2 & 48.2 & 29.7 & 67.4 & 31.7 & 38.5 & 36.7 \\
\textbf{Sparse R-CNN} & {R101} & 14.4 & 31.1 & 26.4 & \cellcolor{gray!20}23.5 & 21.8 & 45.2 & 24.6 & 66.1 & 28.9 & 37.7 & 32.9 \\
\textbf{YOLOv3} & {DN53} & \underline{12.9} & 23.2 & 25.8 & 26.9 & \textbf{\cellcolor{gray!20}12.4} & 39.8 & 22.8 & 63.6 & \underline{20.0} & 35.8 & 30.1 \\
\textbf{YOLOX} & {CSP-L} & 36.5 & 47.4 & 47.0 & 47.1 & 29.2 & \cellcolor{gray!20}50.6 & 41.3 & 71.2 & 45.7 & 51.0 & 46.3 \\
\textbf{DETR} & {R50} & \textbf{8.6} & 23.2 & \textbf{20.4} & \underline{22.2} & \underline{16.4} & 39.2 & \underline{\cellcolor{gray!20}15.8} & 65.0 & 23.5 & 34.5 & 28.1 \\
\textbf{DINO} & {Swin-L} & 42.6 & 49.6 & 52.5 & 53.0 & 38.6 & 55.5 & 47.7 & \cellcolor{gray!20}67.9 & 49.1 & 54.6 & 49.2 \\
\textbf{Mask R-CNN (Swin)} & {Swin-B} & 18.8 & \underline{21.3} & \underline{21.7} & \textbf{20.0} & 18.8 & \textbf{30.9} & \textbf{15.5} & \textbf{53.0} & \textbf{\cellcolor{gray!20}15.5} & \underline{27.5} & \textbf{25.3} \\
\textbf{ViTDet} & {ViT-B} & 16.0 & \underline{21.3} & 25.4 & 22.5 & 20.3 & \underline{36.8} & 19.4 & \underline{57.9} & 20.8 & \textbf{\cellcolor{gray!20}14.6} & \underline{26.7} \\
\bottomrule
\end{tabular}%
}
\caption{\textbf{Surrogate-Wise Black-Box Transferability of FS-V (Ours) ($mAR$)}. Values represent target performance under FS-V attack using different surrogate architectures (lower percentages denote more successful attacks). The diagonal shaded cells represent white-box settings. We show the black-box transfer mean (excluding the white-box diagonal) for each surrogate.}
\label{tab:surrogate_vanishing_transfer_matrix}
\end{table*}

\subsection{Surrogate Backbone Architecture Analysis}

We evaluate the influence of the surrogate backbone architecture on the outbound transferability of FS-V (cf. Table~\ref{tab:surrogate_vanishing_transfer_matrix}).

The Mask R-CNN surrogate configured with a Swin-B backbone achieves the most effective overall transfer, degrading the target models to a black-box mAR of 25.3\%. Similarly, the ViTDet surrogate configured with a plain ViT-B backbone achieves a competitive mAR of 26.7\%. These results outperform classic convolutional backbones, such as Faster R-CNN with a ResNet-50 backbone at 34.2\% and ConvNeXt at 32.2\%, indicating that hierarchical Vision Transformer backbones can yield stronger transferability than convolutional ones. The multi-scale features of hierarchical self-attention blocks seem to capture generalized semantic properties that transfer across architectural families. However, plain Vision Transformer backbones show weaker generalization when transferring outbound to convolutional networks. The plain ViT-B backbone of ViTDet transfers effectively to attention-based targets, degrading Swin-B Mask R-CNN by 38.4 percentage points to 20.8\%. In contrast, it is less effective against convolutional targets, degrading FCOS by 34.7 percentage points to 25.4\%. This represents a difference of 3.7 percentage points in transfer degradation. This difference may occur because plain Vision Transformers lack the local translation-invariance inductive priors of convolutional networks, producing feature distributions that align less naturally.

Prior research in image classification shows that large surrogate models yield poor outward transferability~\cite{naseer2022on}. Consistent with this capacity anomaly, the DINO surrogate with a Swin-L backbone exhibits weak transferability, reaching a black-box mean recall of 49.2\%, compared to 25.3\% for the Swin-B Mask R-CNN surrogate. We observe a similar trend within the convolutional detector families. The CSP-L backbone of YOLOX yields a weak black-box mean recall of 46.3\%, which is 16.2 percentage points higher than the smaller DarkNet-53 backbone of YOLOv3 at 30.1\%. These observations are consistent with the hypothesis that higher surrogate capacity may lead feature-suppression gradients to overfit the surrogate representation space, reducing transfer to smaller target architectures.

\begin{figure}[t]
    \centering
    \includegraphics[width=0.62\linewidth]{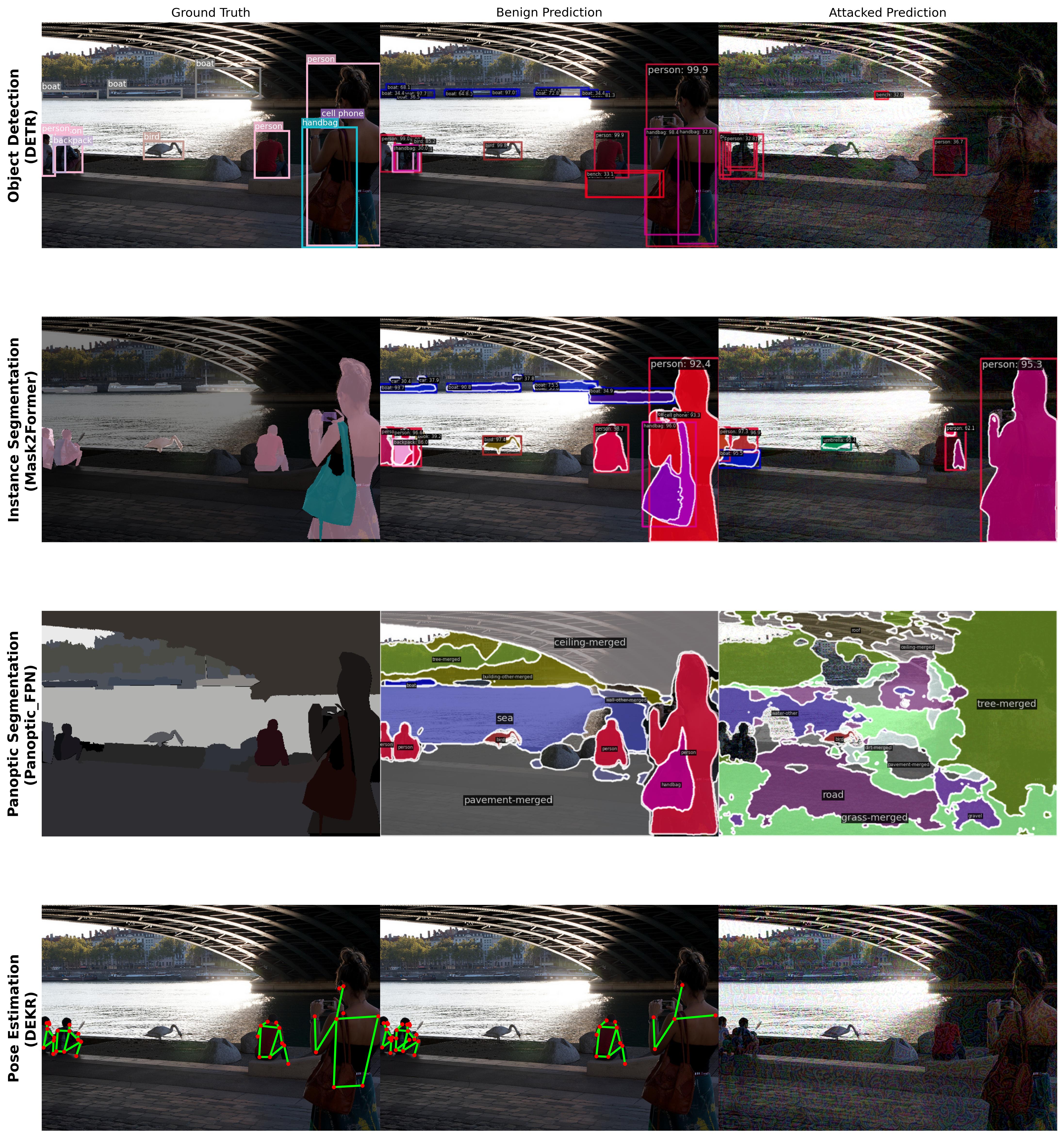}
    \caption{\textbf{Qualitative Vanishing Results Across Tasks.} Visual analysis of predictions under FS-V across four different tasks: Object Detection using Faster R-CNN, Instance Segmentation using Mask2Former, Panoptic Segmentation using Panoptic FPN, and Human Pose Estimation using DEKR. Rows display predictions under attacks optimized specifically for each task. Columns present ground-truth annotations, benign predictions, and adversarial predictions showing vanishing of boxes, masks, joint keypoints and modified segment masks.}
    \label{fig:multitask_vanishing}
\end{figure}

\subsection{Task-Head-Independent Transfer Results}

We evaluate the task-head-independent applicability of FS-V by transferring perturbations to instance segmentation, panoptic segmentation, and human pose estimation. Table~\ref{tab:task_agnostic_transfer_matrix} reports the quantitative transferability results across these tasks.

\begin{table*}[t]
\centering

\scriptsize
\setlength{\tabcolsep}{5.0pt}
\resizebox{\textwidth}{!}{%
\begin{tabular}{llccccl @{\hspace{16pt}} llccccl}
\toprule
\multicolumn{6}{c}{\normalsize\textbf{(a) Instance Segmentation ($mAR_{\text{mask}}$)}} & \multicolumn{6}{c}{\normalsize\textbf{(b) Panoptic Segmentation ($RQ$)}} \\
\cmidrule(r{16pt}){1-6} \cmidrule(l){7-12}
\textbf{Target Model} & & \rotatebox{90}{Cascade\_Mask} & \rotatebox{90}{M2F-Inst} & \rotatebox{90}{QueryInst} & \textbf{Black-Box} & \textbf{Target Model} & & \rotatebox{90}{M2F-Pan} & \rotatebox{90}{MaskFormer} & \rotatebox{90}{P-FPN} & \textbf{Black-Box} \\
\textbf{Backbone} & & \rotatebox{90}{R50} & \rotatebox{90}{Swin-T} & \rotatebox{90}{R50} & \textbf{Mean} & \textbf{Backbone} & & \rotatebox{90}{Swin-T} & \rotatebox{90}{R50} & \rotatebox{90}{R50} & \textbf{Mean} \\
\midrule
\rowcolor{gray!12} \textbf{Clean Perf.} & & 35.9 & 44.7 & 37.5 & - & \textbf{Clean Perf.} & & 63.4 & 57.2 & 49.3 & - \\
\midrule
\textbf{Surrogate Model} & \textbf{Backbone} & & & & & \textbf{Surrogate Model} & \textbf{Backbone} & & & & \\
\midrule
\textbf{Cascade Mask} & {R50} & \textbf{\cellcolor{gray!20}8.1} & \underline{25.2} & \textbf{9.9} & \textbf{17.6} & \textbf{Mask2Former} & {Swin-T} & \textbf{\cellcolor{gray!20}32.6} & \underline{33.0} & \underline{30.3} & \underline{31.6} \\
\textbf{Mask2Former} & {Swin-T} & \underline{20.9} & \textbf{\cellcolor{gray!20}20.9} & \underline{20.9} & \underline{20.9} & \textbf{Panoptic FPN} & {R50} & \underline{41.5} & \textbf{21.1} & \textbf{\cellcolor{gray!20}13.5} & \textbf{31.3} \\
\bottomrule
\end{tabular}%
}

\vspace{3mm}

{\normalsize\textbf{(c) Pose Estimation ($AR$)}}\par\vspace{1.5mm}
\scriptsize
\setlength{\tabcolsep}{5.0pt}
\resizebox{0.88\textwidth}{!}{%
\begin{tabular}{llcccccccl}
\toprule
\textbf{Target Model} & & \rotatebox{90}{CID} & \rotatebox{90}{DEKR} & \rotatebox{90}{HRNetPose} & \rotatebox{90}{RTMO} & \rotatebox{90}{RTMPose} & \rotatebox{90}{ViTPose} & \rotatebox{90}{YOLOX-P} & \textbf{Black-Box} \\
\textbf{Backbone} & & \rotatebox{90}{HR48} & \rotatebox{90}{HR32} & \rotatebox{90}{HR32} & \rotatebox{90}{CSP-L} & \rotatebox{90}{CSPNext-L} & \rotatebox{90}{ViT-B} & \rotatebox{90}{CSP-M} & \textbf{Mean} \\
\midrule
\rowcolor{gray!12} \textbf{Clean Performance} & & 76.5 & 73.5 & 79.7 & 74.8 & 79.1 & 80.8 & 73.3 & - \\
\midrule
\textbf{Surrogate Model} & \textbf{Backbone} \\
\midrule
\textbf{DEKR} & {HR32} & \textbf{16.3} & \textbf{\cellcolor{gray!20}4.0} & \textbf{41.3} & \textbf{37.8} & \textbf{49.8} & \textbf{58.8} & \textbf{34.8} & \textbf{39.8} \\
\textbf{ViTPose} & {ViT-B} & \underline{43.8} & \underline{36.8} & \underline{58.1} & \underline{54.7} & \underline{60.4} & \underline{\cellcolor{gray!20}60.6} & \underline{51.9} & \underline{50.9} \\
\bottomrule
\end{tabular}%
}

\caption{\textbf{Surrogate-Wise Black-Box Transferability of FS-V (Ours) Across Diverse Vision Tasks}. We report target performance under FS-V attack across: (a) Instance Segmentation ($mAR_{\text{mask}}$), (b) Panoptic Segmentation ($RQ$), and (c) Pose Estimation ($AR$). Values represent target performance under attack (lower percentages denote more successful attacks). Shaded diagonal cells indicate white-box evaluations, and the final column shows the black-box transfer mean (excluding the white-box diagonal) for each surrogate. Backbones are abbreviated as R50 for ResNet-50, HR32/HR48 for HRNet-W32/W48, and CSP-L/CSPNext-L/CSP-M for CSP-based backbones.}
\label{tab:task_agnostic_transfer_matrix}
\end{table*}

The qualitative vanishing results across tasks are visualized in Figure~\ref{fig:multitask_vanishing}, showing how perturbations transfer to target architectures. We provide additional qualitative visualizations in Appendix~\ref{sec:app_qual}. For instance-centric tasks like object detection, instance segmentation, and pose estimation, the attack erases boxes, masks, and keypoints, whereas for panoptic segmentation the vanishing is more nuanced. Since this model requires dense pixel-level labeling, foreground instances such as persons or handbags are suppressed, and the model replaces them with background categories like grass, road, or merged trees. This suggests that suppressing backbone activations effectively removes the foreground semantic signals, forcing the task heads to classify the affected regions as background stuff. Across all three evaluation tasks, the quantitative results show that the cross-architecture transfer gap between convolutional networks and Vision Transformers remains a dominant factor. When transferring from convolutional surrogates to Transformer targets, the transferability is weaker than within-family transfer. In instance segmentation (Table~\ref{tab:task_agnostic_transfer_matrix}a), the Cascade Mask R-CNN surrogate degrades the convolutional QueryInst target to 9.9\% under attack, but only degrades the attention-based Mask2Former target to 25.2\%. We observe a similar trend in panoptic segmentation (Table~\ref{tab:task_agnostic_transfer_matrix}b), where convolutional surrogates degrade convolutional targets significantly more than attention-based targets such as Mask2Former. In human pose estimation (Table~\ref{tab:task_agnostic_transfer_matrix}c), the CNN-based DEKR surrogate yields its weakest transfer when targeting the Transformer-based ViTPose target, where the keypoint recall remains at 58.8\%. 

Furthermore, these results support our previous findings regarding backbone architecture characteristics. The Swin-based Mask2Former surrogate achieves stable transfer across target architectures, degrading the targets uniformly in instance segmentation (Table~\ref{tab:task_agnostic_transfer_matrix}a) to 20.9\% and in panoptic segmentation (Table~\ref{tab:task_agnostic_transfer_matrix}b) to a mean of 31.6\%. This behavior aligns with the hypothesis that hierarchical self-attention blocks capture generalized visual representations that translate across different architectural paradigms. Conversely, the plain Transformer backbone of ViTPose shows weaker outbound transfer to convolutional targets than the CNN-based DEKR surrogate, which may indicate that the lack of local translation-invariance priors in plain Transformers limits their outbound generalization to convolutional target heads.

These quantitative and qualitative evaluations show that representation-level suppression allows for task-head-independent results with the vanishing of main foreground instances across all tasks. We hypothesize that this transferability stems from the shared backbone structures used by diverse dense prediction models to extract visual features, where suppressing intermediate activations reduces the semantic representations available to task heads and leads to vanishing without task-specific optimization. We evaluate defensive purification robustness in Appendix~\ref{sec:app_defense}, object scale sensitivity in Appendix~\ref{sec:app_scale}, and generalization on Pascal VOC in Appendix~\ref{sec:app_voc}.

\section{Conclusion}
\label{sec:conclusion}

In this work, we presented Feature Suppression for Vanishing, a transferable representation-level attack designed to force the disappearance of object detections on unseen target architectures. To deceive task heads and avoid head-centric overfitting, FS-V suppresses intermediate backbone feature activations directly. Through evaluations on the MS COCO benchmark, we showed that our method achieves superior black-box transferability compared to prediction-level attacks, successfully bridging the cross-architecture barrier between convolutional networks and Vision Transformers. Furthermore, we showed that backbone-level feature suppression is task-head-independent, achieving vanishing in panoptic segmentation and human pose estimation without task-specific modifications. Finally, our architectural analysis revealed that hierarchical Vision Transformer backbones yield the most transferable gradients, while large surrogate models can exhibit poor outward transferability due to feature-space overfitting.

Ultimately, these findings show that representation-level vulnerabilities represent a critical threat to dense scene analysis pipelines. Since diverse tasks rely on shared backbone structures to extract visual features, suppressing intermediate activations deprives task heads of semantic representations, leading to vanishing across tasks. We hope these insights inspire future research into representation-level defense mechanisms to secure visual perception models.

\subsubsection*{Acknowledgements}
This work was supported under the FactoryIA supercomputer (funded by the Ile-de-France Regional Council), and by a State grant managed by the French National Research Agency under ``France 2030'' (grant reference ANR-22-PECY-0011, COMPROMIS project). The authors also thank all research partners and open-source contributors whose tools supported this work.

\bibliographystyle{splncs04}
\bibliography{main}

\clearpage
\appendix
\renewcommand{\thefigure}{S\arabic{figure}}
\renewcommand{\thetable}{S\arabic{table}}
\renewcommand{\theequation}{S\arabic{equation}}
\renewcommand{\thesubsection}{S\arabic{subsection}}

\begin{center}
    \Large \textbf{} \\
    \vspace{0.5em}
    \large \textbf{-- Supplementary Material --}
\end{center}

This supplementary material provides complete algorithmic specifications and extended empirical evaluations to support the core insights presented in the main manuscript. Specifically, the appendix is structured as follows:

\begin{itemize}
    \item \textbf{Appendix A: Optimization Algorithm} Step-by-step pseudo-code for the Feature Suppression for Vanishing optimization pipeline.
    \item \textbf{Appendix B: Defensive Purification Robustness} Evaluation of transferability under standard input-purification defense mechanisms, specifically JPEG compression and bit depth reduction.
    \item \textbf{Appendix C: Object Scale Sensitivity} Recall categorized across small, medium, and large object sizes.
    \item \textbf{Appendix D: Generalization on Pascal VOC} Outbound transferability evaluations on the Pascal VOC dataset to verify generalization beyond MS COCO.
    \item \textbf{Appendix E: Qualitative Visualizations} Visual comparison grid of benign and adversarial images across all compared attacks.
    \item \textbf{Appendix F: Ablation Study} Ablation study evaluating the contribution of momentum and stochastic transformations to transfer performance.
    \item \textbf{Appendix G: Sensitivity to the Number of Iterations and Perturbation Budget} Sensitivity analysis of transfer performance with respect to the number of optimization iterations and the perturbation budget.
    \item \textbf{Appendix H: Layer-Wise Sensitivity Analysis} Layer-wise sensitivity evaluations across backbone stages using the DETR surrogate architecture.
    \item \textbf{Appendix I: Perceptual Quality Analysis} Perceptual similarity and distortion evaluations (SSIM, LPIPS) across all compared adversarial attacks.
    \item \textbf{Appendix J: Extended Vanishing Evaluation} Complete per-target vanishing evaluations (Empty-Image Rate and residual mean detections per image) across all 10 victim detector architectures at confidence threshold $\tau=0.3$.
    \item \textbf{Appendix K: Extended Surrogate Transferability Matrix} Complete 10-surrogate black-box transferability matrix ($mAR$) comparing FS-V against TOG-V across all 10 victim detector architectures.
\end{itemize}

\clearpage

\subsection{Appendix A: Optimization Algorithm}\label{sec:app_algo}

We present the optimization details of FS-V. Algorithm~\ref{alg:fsv_optimization} outlines the execution of our feature suppression pipeline. Operating under a zero-knowledge threat model, the pipeline eliminates dependencies on labels, target task heads, or task-specific loss formulations by optimizing exclusively against backbone feature activations.

\begin{algorithm}[h]
\caption{Feature Suppression for Vanishing (FS-V)}
\label{alg:fsv_optimization}
\begin{algorithmic}[1]
\REQUIRE Clean image $x$, surrogate backbone stages $\{G_i\}_{i \in \mathcal{S}}$, perturbation budget $\epsilon$, iterations $K$, step size $\alpha$, momentum decay $\mu$.
\ENSURE Perturbed image $x_{\text{adv}}$.
\STATE Initialize $x_{\text{adv}}^0 \leftarrow x, \quad m_0 \leftarrow \mathbf{0}$
\FOR{$t = 0$ \TO $K-1$}
    \STATE Sample stochastic transformation pipeline $T \sim \mathcal{T}$
    \STATE Compute feature suppression loss:
    \STATE $\quad \mathcal{L}_{\text{feat}} \leftarrow \frac{1}{|\mathcal{S}|} \sum_{i \in \mathcal{S}} \text{MSE}\left(G_i(T(x_{\text{adv}}^t)), \mathbf{0}\right)$
    \STATE Compute gradient:
    \STATE $\quad g_t \leftarrow \nabla_{x_{\text{adv}}^t} \mathcal{L}_{\text{feat}}$
    \STATE Update momentum:
    \STATE $\quad m_{t+1} \leftarrow \mu \cdot m_t + \frac{g_t}{\|g_t\|_1}$
    \STATE Update perturbed image:
    \STATE $\quad x_{\text{adv}}^{t+1} \leftarrow \text{Clip}_{x, \epsilon}\left( x_{\text{adv}}^t - \alpha \cdot \text{sign}(m_{t+1}) \right)$
\ENDFOR
\RETURN $x_{\text{adv}}^K$
\end{algorithmic}
\end{algorithm}

\clearpage

\subsection{Appendix B: Defensive Purification Robustness}\label{sec:app_defense}

We evaluate the robustness of FS-V against two defensive purification techniques: JPEG compression (quality factor 75) and 4-bit depth reduction. The black-box transfer results are reported in Table~\ref{tab:vanishing_transfer_matrix_jpeg} and Table~\ref{tab:vanishing_transfer_matrix_bit} respectively. (LGP is excluded from these evaluations due to its weak baseline performance in undefended settings).

First, we still obtain sizable target recall degradations under these simple defenses, showing that FS-V remains highly effective when defended. Under JPEG compression, the black-box mean recall of FS-V is degraded to 29.9\% on the DETR surrogate. Similarly, under bit-depth reduction, the mean recall is degraded to 29.1\% on the same surrogate.

Second, FS-V consistently out-transfers prediction-level attacks under both defenses. Crucially, even on the Faster R-CNN surrogate under the JPEG defense, FS-V achieves a black-box mean recall of 34.1\%, outperforming TOG-V (35.8\%) and AFOG-V (37.0\%), reversing the trend observed in the undefended settings. These results indicate that feature-level suppression attacks remain non-trivial to defend against using standard input purification methods.

\begin{table*}[t]
\centering
\scriptsize
\setlength{\tabcolsep}{3.0pt}
\resizebox{\textwidth}{!}{%
\begin{tabular}{llccccccccccl}
\toprule
\textbf{Target Model} & & \rotatebox{90}{F-RCNN} & \rotatebox{90}{M-RCNN} & \rotatebox{90}{FCOS} & \rotatebox{90}{Sparse R-CNN} & \rotatebox{90}{YOLOv3} & \rotatebox{90}{YOLOX} & \rotatebox{90}{DETR} & \rotatebox{90}{DINO} & \rotatebox{90}{M-RCNN} & \rotatebox{90}{M-RCNN} & \textbf{Black-Box} \\
\textbf{Backbone} & & \rotatebox{90}{R50} & \rotatebox{90}{Conv-B} & \rotatebox{90}{R50} & \rotatebox{90}{R101} & \rotatebox{90}{DN53} & \rotatebox{90}{CSP-L} & \rotatebox{90}{R50} & \rotatebox{90}{Swin-L} & \rotatebox{90}{Swin-B} & \rotatebox{90}{ViT-B} & \textbf{Mean} \\
\midrule
\rowcolor{gray!12} \textbf{Clean Performance} & & 49.7 & 57.1 & 58.5 & 59.9 & 42.6 & 60.8 & 54.2 & 75.4 & 56.9 & 61.9 & - \\
\midrule
\textbf{Surrogate Model} & \textbf{Attack} \\
\midrule
\multirow{4}{*}{\textbf{Faster R-CNN}} & \textbf{FS-V (Ours)} & \cellcolor{gray!20}14.2 & 32.2 & \textbf{27.0} & \textbf{27.4} & \textbf{21.1} & 45.4 & 22.8 & \textbf{63.6} & \textbf{29.2} & \textbf{38.0} & \textbf{34.1} \\
 & TOG-V & \textbf{\cellcolor{gray!20}2.6} & \textbf{28.6} & \underline{28.8} & \underline{31.1} & \underline{27.8} & \textbf{43.4} & \textbf{20.2} & \underline{65.9} & \underline{32.8} & \underline{43.7} & \underline{35.8} \\
 & AFOG-V & \underline{\cellcolor{gray!20}2.8} & \underline{30.1} & 29.4 & 32.2 & 29.0 & \underline{44.5} & \underline{21.0} & 67.1 & 34.5 & 45.4 & 37.0 \\
 & EBAD-V & \cellcolor{gray!20}11.9 & 41.5 & 42.4 & 43.3 & 33.4 & 50.5 & 33.5 & 69.6 & 43.6 & 51.6 & 45.5 \\
\midrule
\multirow{4}{*}{\textbf{YOLOv3}} & \textbf{FS-V (Ours)} & \textbf{17.7} & \textbf{31.9} & \textbf{32.2} & \textbf{32.3} & \cellcolor{gray!20}19.5 & \textbf{44.0} & \textbf{26.3} & \textbf{64.9} & \textbf{31.0} & \textbf{41.2} & \textbf{35.7} \\
 & TOG-V & \underline{24.4} & \underline{33.4} & \underline{36.5} & \underline{37.2} & \textbf{\cellcolor{gray!20}0.8} & \underline{44.3} & \underline{31.8} & \underline{65.4} & \underline{35.3} & \underline{44.8} & \underline{39.2} \\
 & AFOG-V & 26.5 & 34.9 & 38.4 & 38.9 & \underline{\cellcolor{gray!20}0.9} & 46.0 & 33.5 & 66.7 & 37.2 & 46.6 & 41.0 \\
 & EBAD-V & 33.6 & 44.3 & 46.2 & 46.8 & \cellcolor{gray!20}11.4 & 51.1 & 41.3 & 69.6 & 44.7 & 52.4 & 47.8 \\
\midrule
\multirow{4}{*}{\textbf{DETR}} & \textbf{FS-V (Ours)} & \textbf{10.0} & \textbf{25.3} & \textbf{21.6} & \textbf{24.0} & \textbf{18.2} & \textbf{40.7} & \textbf{\cellcolor{gray!20}17.4} & \textbf{63.6} & \textbf{27.4} & \textbf{38.7} & \textbf{29.9} \\
 & TOG-V & \underline{22.1} & \underline{37.1} & \underline{38.8} & \underline{38.2} & \underline{31.3} & \underline{47.3} & \underline{\cellcolor{gray!20}19.5} & \underline{67.3} & \underline{39.0} & \underline{47.9} & \underline{41.0} \\
 & AFOG-V & 23.3 & 38.4 & 40.2 & 39.9 & 32.2 & 48.6 & \cellcolor{gray!20}19.9 & 68.3 & 40.7 & 49.6 & 42.4 \\
 & EBAD-V & 33.0 & 47.3 & 48.1 & 48.1 & 35.7 & 53.3 & \cellcolor{gray!20}35.8 & 71.1 & 47.4 & 55.0 & 48.8 \\
\midrule
\multirow{4}{*}{\textbf{Mask R-CNN (Swin)}} & \textbf{FS-V (Ours)} & 20.7 & 26.4 & \textbf{24.2} & \textbf{22.0} & \textbf{21.1} & \textbf{35.9} & \textbf{17.5} & \textbf{51.2} & \cellcolor{gray!20}19.9 & \textbf{32.5} & \textbf{27.9} \\
 & TOG-V & \textbf{17.5} & \textbf{19.1} & \underline{31.5} & \underline{32.2} & \underline{24.0} & \underline{38.4} & \underline{26.5} & \underline{61.0} & \textbf{\cellcolor{gray!20}4.2} & \underline{35.1} & \underline{31.7} \\
 & AFOG-V & \underline{19.0} & \underline{21.0} & 33.3 & 33.7 & 25.4 & 40.4 & 28.1 & 62.5 & \underline{\cellcolor{gray!20}4.9} & 37.3 & 33.4 \\
 & EBAD-V & 34.3 & 43.1 & 47.8 & 48.1 & 34.6 & 51.6 & 42.0 & 69.4 & \cellcolor{gray!20}28.2 & 52.5 & 47.0 \\
\bottomrule
\end{tabular}%
}
\caption{\textbf{Black-Box Transferability for Vanishing Attacks on Object Detection under JPEG Compression Defense ($mAR$)}. Values represent target performance under attack with JPEG compression (quality factor 75) defense (lower percentages denote more successful attacks). Diagonal shaded cells represent white-box settings.}
\label{tab:vanishing_transfer_matrix_jpeg}
\end{table*}

\begin{table*}[t]
\centering
\scriptsize
\setlength{\tabcolsep}{3.0pt}
\resizebox{\textwidth}{!}{%
\begin{tabular}{llccccccccccl}
\toprule
\textbf{Target Model} & & \rotatebox{90}{F-RCNN} & \rotatebox{90}{M-RCNN} & \rotatebox{90}{FCOS} & \rotatebox{90}{Sparse R-CNN} & \rotatebox{90}{YOLOv3} & \rotatebox{90}{YOLOX} & \rotatebox{90}{DETR} & \rotatebox{90}{DINO} & \rotatebox{90}{M-RCNN} & \rotatebox{90}{M-RCNN} & \textbf{Black-Box} \\
\textbf{Backbone} & & \rotatebox{90}{R50} & \rotatebox{90}{Conv-B} & \rotatebox{90}{R50} & \rotatebox{90}{R101} & \rotatebox{90}{DN53} & \rotatebox{90}{CSP-L} & \rotatebox{90}{R50} & \rotatebox{90}{Swin-L} & \rotatebox{90}{Swin-B} & \rotatebox{90}{ViT-B} & \textbf{Mean} \\
\midrule
\rowcolor{gray!12} \textbf{Clean Performance} & & 48.6 & 56.2 & 57.9 & 59.2 & 41.9 & 60.1 & 53.3 & 75.0 & 56.0 & 61.5 & - \\
\midrule
\textbf{Surrogate Model} & \textbf{Attack} \\
\midrule
\multirow{4}{*}{\textbf{Faster R-CNN}} & \textbf{FS-V (Ours)} & \cellcolor{gray!20}14.8 & 33.3 & 28.2 & \underline{28.5} & \textbf{21.2} & 44.9 & 24.1 & \textbf{65.4} & \textbf{29.0} & \textbf{36.1} & 34.5 \\
 & TOG-V & \textbf{\cellcolor{gray!20}1.1} & \textbf{25.7} & \textbf{24.0} & \textbf{26.0} & \underline{28.1} & \textbf{41.2} & \underline{13.8} & \underline{66.0} & \underline{29.1} & \underline{40.3} & \textbf{32.7} \\
 & AFOG-V & \underline{\cellcolor{gray!20}1.2} & \underline{26.0} & \underline{24.1} & \textbf{26.0} & 28.9 & \underline{42.0} & \textbf{13.1} & 66.7 & 29.8 & 42.2 & \underline{33.2} \\
 & EBAD-V & \cellcolor{gray!20}3.7 & 39.8 & 37.9 & 37.9 & 33.7 & 50.1 & 22.3 & 69.7 & 41.6 & 49.8 & 42.5 \\
\midrule
\multirow{4}{*}{\textbf{YOLOv3}} & \textbf{FS-V (Ours)} & \textbf{14.6} & \textbf{25.1} & \textbf{27.9} & \textbf{28.6} & \cellcolor{gray!20}13.9 & \textbf{40.7} & \textbf{24.3} & \textbf{63.6} & \textbf{22.2} & \textbf{36.3} & \textbf{31.5} \\
 & TOG-V & \underline{25.5} & \underline{32.0} & \underline{37.3} & \underline{37.7} & \underline{\cellcolor{gray!20}0.3} & \underline{43.0} & \underline{33.3} & \underline{66.5} & \underline{34.3} & \underline{43.2} & \underline{39.2} \\
 & AFOG-V & 27.1 & 33.2 & 38.5 & 39.0 & \textbf{\cellcolor{gray!20}0.2} & 44.1 & 34.5 & 67.2 & 35.9 & 44.7 & 40.5 \\
 & EBAD-V & 35.0 & 44.4 & 47.3 & 47.5 & \cellcolor{gray!20}2.5 & 51.3 & 42.2 & 70.1 & 44.7 & 51.8 & 48.3 \\
\midrule
\multirow{4}{*}{\textbf{DETR}} & \textbf{FS-V (Ours)} & \textbf{9.4} & \textbf{24.3} & \textbf{22.1} & \textbf{23.8} & \textbf{17.6} & \textbf{40.0} & \cellcolor{gray!20}17.2 & \textbf{64.6} & \textbf{24.6} & \textbf{35.2} & \textbf{29.1} \\
 & TOG-V & \underline{18.5} & \underline{34.9} & \underline{37.1} & \underline{35.5} & \underline{31.7} & \underline{46.6} & \underline{\cellcolor{gray!20}12.2} & \underline{67.3} & \underline{37.2} & \underline{46.0} & \underline{39.4} \\
 & AFOG-V & 18.8 & 35.8 & 38.3 & 36.2 & 32.3 & 47.4 & \textbf{\cellcolor{gray!20}11.1} & 68.0 & 38.6 & 47.9 & 40.4 \\
 & EBAD-V & 25.2 & 46.5 & 46.2 & 44.4 & 36.0 & 53.4 & \cellcolor{gray!20}14.1 & 71.2 & 47.1 & 53.9 & 47.1 \\
\midrule
\multirow{4}{*}{\textbf{Mask R-CNN (Swin)}} & \textbf{FS-V (Ours)} & 20.0 & 22.9 & \textbf{23.3} & \textbf{21.6} & \textbf{20.1} & \textbf{32.9} & \textbf{17.1} & \textbf{53.0} & \cellcolor{gray!20}17.1 & \textbf{29.2} & \textbf{26.7} \\
 & TOG-V & \textbf{15.6} & \textbf{12.4} & \underline{29.9} & \underline{29.8} & \underline{22.6} & \underline{33.2} & \underline{24.9} & \underline{58.6} & \textbf{\cellcolor{gray!20}0.5} & \underline{29.7} & \underline{28.5} \\
 & AFOG-V & \underline{16.7} & \underline{12.7} & 31.1 & 30.7 & 24.1 & 35.3 & 26.2 & 59.2 & \underline{\cellcolor{gray!20}0.6} & 31.5 & 29.7 \\
 & EBAD-V & 34.3 & 39.6 & 47.5 & 47.3 & 34.7 & 51.1 & 42.0 & 67.9 & \cellcolor{gray!20}9.4 & 50.6 & 46.1 \\
\bottomrule
\end{tabular}%
}
\caption{\textbf{Black-Box Transferability for Vanishing Attacks on Object Detection under Bit Reduction Defense ($mAR$)}. Values represent target performance under attack with 4-bit reduction defense (lower percentages denote more successful attacks). Diagonal shaded cells represent white-box settings.}
\label{tab:vanishing_transfer_matrix_bit}
\end{table*}

\clearpage

\subsection{Appendix C: Object Scale Sensitivity}\label{sec:app_scale}

We evaluate how object scale impacts the black-box transferability of vanishing attacks across small, medium, and large object sizes. The scale-specific transfer results are summarized in Table~\ref{tab:vanishing_transfer_matrix_scale}.

First, we observe that vanishing vulnerability is inversely proportional to object scale. Across all surrogates, small objects are the most vulnerable, with FS-V degrading small object recall to a black-box mean of 14.2\% (from clean baselines up to 63.5\%) on the YOLOv3 surrogate. This susceptibility is expected: as small objects are typically the hardest for detectors to localize in clean images, they are the easiest to disrupt under adversarial perturbations.

Second, the transferability advantage of FS-V over prediction-level attacks (TOG-V and AFOG-V) becomes increasingly pronounced as object scale increases. Because bigger objects are more recognizable by detectors, they are inherently harder to attack. Under these challenging conditions, prediction-level attacks overfit to surrogate heads and fail to transfer, whereas FS-V's direct feature suppression scales robustly. For instance, on the DETR surrogate, the performance gap between FS-V and TOG-V grows from 3.3 percentage points (pp) at small scale to 12.0 pp at medium scale, and reaches 18.3 pp at large scale, highlighting the efficacy of FS-V on larger objects.

\begin{table*}[p]
\centering

\textbf{(a) Small Scale ($mAR_{\text{small}}$)}
\vspace{0.5mm}

\tiny
\setlength{\tabcolsep}{2.5pt}
\resizebox{0.65\textwidth}{!}{%
\begin{tabular}{llccccccccccl}
\toprule
\textbf{Target Model} & & \rotatebox{90}{F-RCNN} & \rotatebox{90}{M-RCNN} & \rotatebox{90}{FCOS} & \rotatebox{90}{Sparse R-CNN} & \rotatebox{90}{YOLOv3} & \rotatebox{90}{YOLOX} & \rotatebox{90}{DETR} & \rotatebox{90}{DINO} & \rotatebox{90}{M-RCNN} & \rotatebox{90}{M-RCNN} & \textbf{Black-Box} \\
\textbf{Backbone} & & \rotatebox{90}{R50} & \rotatebox{90}{Conv-B} & \rotatebox{90}{R50} & \rotatebox{90}{R101} & \rotatebox{90}{DN53} & \rotatebox{90}{CSP-L} & \rotatebox{90}{R50} & \rotatebox{90}{Swin-L} & \rotatebox{90}{Swin-B} & \rotatebox{90}{ViT-B} & \textbf{Mean} \\
\midrule
\rowcolor{gray!12} \textbf{Clean Performance} & & 32.6 & 42.7 & 40.9 & 40.9 & 23.0 & 44.0 & 28.7 & 63.5 & 42.4 & 46.3 & - \\
\midrule
\textbf{Surrogate Model} & \textbf{Attack} \\
\midrule
\multirow{5}{*}{\textbf{Faster R-CNN}} & \textbf{FS-V (Ours)} & \cellcolor{gray!20}7.9 & 19.0 & \underline{14.5} & 14.1 & \textbf{8.4} & 26.0 & 10.1 & 45.9 & 15.5 & \underline{20.6} & 19.3 \\
 & TOG-V & \textbf{\cellcolor{gray!20}0.1} & \textbf{9.3} & \textbf{7.7} & \textbf{7.3} & \underline{10.6} & \textbf{18.3} & \textbf{2.4} & \textbf{42.1} & \textbf{11.1} & \textbf{20.3} & \textbf{14.3} \\
 & AFOG-V & \textbf{\cellcolor{gray!20}0.1} & \underline{10.5} & \textbf{7.7} & \underline{8.2} & 12.0 & \underline{20.0} & \underline{2.5} & \underline{43.9} & \underline{12.3} & 23.2 & \underline{15.6} \\
 & EBAD-V & \underline{\cellcolor{gray!20}0.7} & 20.7 & 16.1 & 14.6 & 15.2 & 28.5 & 5.7 & 48.9 & 21.3 & 29.9 & 22.3 \\
 & LGP & \cellcolor{gray!20}15.7 & 27.6 & 24.0 & 23.0 & 15.4 & 30.8 & 15.3 & 50.7 & 25.9 & 32.9 & 27.3 \\
\midrule
\multirow{5}{*}{\textbf{YOLOv3}} & \textbf{FS-V (Ours)} & \textbf{4.0} & \textbf{10.1} & \textbf{10.1} & \textbf{11.4} & \cellcolor{gray!20}3.5 & \textbf{18.9} & \textbf{7.5} & \textbf{40.2} & \textbf{7.2} & \textbf{18.4} & \textbf{14.2} \\
 & TOG-V & \underline{10.3} & \underline{15.4} & \underline{17.1} & \underline{16.1} & \underline{\cellcolor{gray!20}0.2} & \underline{21.7} & \underline{10.8} & \underline{45.0} & \underline{15.4} & \underline{24.6} & \underline{19.6} \\
 & AFOG-V & 11.9 & 17.4 & 18.4 & 18.3 & \textbf{\cellcolor{gray!20}0.1} & 23.0 & 11.8 & 47.1 & 17.8 & 26.5 & 21.4 \\
 & EBAD-V & 16.9 & 24.7 & 26.2 & 24.3 & \cellcolor{gray!20}0.5 & 29.3 & 16.0 & 51.3 & 24.2 & 31.3 & 27.1 \\
 & LGP & 16.5 & 25.1 & 22.3 & 22.0 & \cellcolor{gray!20}13.4 & 28.2 & 15.6 & 46.2 & 24.0 & 34.0 & 26.0 \\
\midrule
\multirow{5}{*}{\textbf{DETR}} & \textbf{FS-V (Ours)} & \textbf{3.3} & \textbf{10.8} & \textbf{9.5} & \textbf{8.9} & \textbf{5.1} & \textbf{20.9} & \cellcolor{gray!20}5.2 & \underline{44.3} & \textbf{10.3} & \textbf{17.3} & \textbf{14.5} \\
 & TOG-V & \textbf{3.3} & \underline{13.3} & \underline{13.8} & \underline{11.2} & \underline{12.9} & \underline{22.2} & \textbf{\cellcolor{gray!20}0.9} & \textbf{43.9} & \underline{15.3} & \underline{23.9} & \underline{17.8} \\
 & AFOG-V & \underline{3.9} & 14.5 & 14.2 & 12.3 & 13.4 & 24.0 & \underline{\cellcolor{gray!20}1.0} & 46.5 & 16.5 & 26.1 & 19.0 \\
 & EBAD-V & 7.4 & 26.7 & 24.2 & 20.6 & 16.5 & 32.7 & \cellcolor{gray!20}1.9 & 51.7 & 26.9 & 34.4 & 26.8 \\
 & LGP & 17.4 & 27.8 & 26.2 & 24.9 & 15.9 & 32.9 & \cellcolor{gray!20}15.5 & 51.6 & 28.1 & 34.0 & 28.8 \\
\midrule
\multirow{5}{*}{\textbf{Mask R-CNN (Swin)}} & \textbf{FS-V (Ours)} & 11.7 & 14.4 & 12.6 & 12.3 & 8.5 & 18.9 & 8.1 & \underline{33.2} & \cellcolor{gray!20}11.1 & 17.7 & 15.3 \\
 & TOG-V & \textbf{2.9} & \textbf{2.0} & \textbf{9.2} & \textbf{8.6} & \textbf{7.1} & \textbf{12.2} & \textbf{5.3} & \textbf{32.7} & \underline{\cellcolor{gray!20}0.1} & \textbf{10.6} & \textbf{10.1} \\
 & AFOG-V & \underline{3.6} & \underline{2.3} & \underline{10.7} & \underline{10.7} & \underline{8.4} & \underline{14.7} & \underline{6.2} & 33.7 & \textbf{\cellcolor{gray!20}0.0} & \underline{13.2} & \underline{11.5} \\
 & EBAD-V & 14.0 & 17.8 & 24.5 & 22.5 & 14.8 & 29.1 & 15.5 & 45.5 & \cellcolor{gray!20}3.0 & 29.6 & 23.7 \\
 & LGP & 19.2 & 28.0 & 26.5 & 25.7 & 15.4 & 31.5 & 17.2 & 50.8 & \cellcolor{gray!20}25.2 & 32.8 & 27.5 \\
\bottomrule
\end{tabular}%
}

\vspace{2.5mm}

\textbf{(b) Medium Scale ($mAR_{\text{medium}}$)}
\vspace{0.5mm}

\tiny
\setlength{\tabcolsep}{2.5pt}
\resizebox{0.65\textwidth}{!}{%
\begin{tabular}{llccccccccccl}
\toprule
\textbf{Target Model} & & \rotatebox{90}{F-RCNN} & \rotatebox{90}{M-RCNN} & \rotatebox{90}{FCOS} & \rotatebox{90}{Sparse R-CNN} & \rotatebox{90}{YOLOv3} & \rotatebox{90}{YOLOX} & \rotatebox{90}{DETR} & \rotatebox{90}{DINO} & \rotatebox{90}{M-RCNN} & \rotatebox{90}{M-RCNN} & \textbf{Black-Box} \\
\textbf{Backbone} & & \rotatebox{90}{R50} & \rotatebox{90}{Conv-B} & \rotatebox{90}{R50} & \rotatebox{90}{R101} & \rotatebox{90}{DN53} & \rotatebox{90}{CSP-L} & \rotatebox{90}{R50} & \rotatebox{90}{Swin-L} & \rotatebox{90}{Swin-B} & \rotatebox{90}{ViT-B} & \textbf{Mean} \\
\midrule
\rowcolor{gray!12} \textbf{Clean Performance} & & 55.7 & 62.2 & 64.8 & 66.1 & 46.2 & 67.6 & 61.5 & 80.7 & 62.9 & 67.5 & - \\
\midrule
\textbf{Surrogate Model} & \textbf{Attack} \\
\midrule
\multirow{5}{*}{\textbf{Faster R-CNN}} & \textbf{FS-V (Ours)} & \cellcolor{gray!20}15.1 & 34.1 & 27.9 & 28.3 & \textbf{19.8} & 48.3 & 24.3 & \textbf{68.9} & 29.0 & \textbf{37.7} & 35.4 \\
 & TOG-V & \textbf{\cellcolor{gray!20}0.7} & \textbf{22.2} & \underline{19.8} & \underline{23.0} & \underline{27.1} & \textbf{41.7} & \underline{10.9} & \underline{70.4} & \textbf{26.3} & \underline{40.8} & \textbf{31.4} \\
 & AFOG-V & \underline{\cellcolor{gray!20}0.9} & \underline{22.6} & \textbf{19.4} & \textbf{22.7} & 28.0 & \underline{43.0} & \textbf{10.4} & 70.9 & \underline{27.3} & 42.8 & \underline{31.9} \\
 & EBAD-V & \cellcolor{gray!20}3.6 & 39.7 & 36.5 & 37.1 & 34.5 & 53.1 & 19.2 & 74.0 & 43.0 & 52.8 & 43.3 \\
 & LGP & \cellcolor{gray!20}32.7 & 46.0 & 46.2 & 46.7 & 32.9 & 55.4 & 41.6 & 73.3 & 47.3 & 55.8 & 49.5 \\
\midrule
\multirow{5}{*}{\textbf{YOLOv3}} & \textbf{FS-V (Ours)} & \textbf{13.2} & \textbf{23.7} & \textbf{25.3} & \textbf{27.8} & \cellcolor{gray!20}10.8 & \textbf{42.0} & \textbf{23.3} & \textbf{67.5} & \textbf{19.4} & \textbf{37.0} & \textbf{31.0} \\
 & TOG-V & \underline{25.5} & \underline{31.9} & \underline{38.3} & \underline{39.1} & \textbf{\cellcolor{gray!20}0.3} & \underline{45.1} & \underline{33.8} & \underline{70.4} & \underline{34.3} & \underline{45.2} & \underline{40.4} \\
 & AFOG-V & 27.5 & 33.3 & 39.3 & 40.6 & \textbf{\cellcolor{gray!20}0.3} & 46.3 & 36.0 & 71.1 & 36.8 & 46.8 & 42.0 \\
 & EBAD-V & 37.3 & 46.1 & 50.0 & 50.5 & \underline{\cellcolor{gray!20}1.8} & 55.5 & 45.5 & 74.5 & 47.4 & 55.9 & 51.4 \\
 & LGP & 37.7 & 47.0 & 48.4 & 48.3 & \cellcolor{gray!20}32.7 & 54.3 & 44.1 & 72.6 & 47.4 & 57.8 & 50.8 \\
\midrule
\multirow{5}{*}{\textbf{DETR}} & \textbf{FS-V (Ours)} & \textbf{7.7} & \textbf{22.4} & \textbf{19.1} & \textbf{21.9} & \textbf{14.4} & \textbf{40.7} & \cellcolor{gray!20}15.8 & \textbf{68.5} & \textbf{22.6} & \textbf{35.1} & \textbf{28.0} \\
 & TOG-V & 15.9 & \underline{33.9} & \underline{36.6} & \underline{33.9} & \underline{32.3} & \underline{49.5} & \underline{\cellcolor{gray!20}8.2} & \underline{72.1} & \underline{37.5} & \underline{48.3} & \underline{40.0} \\
 & AFOG-V & \underline{15.7} & 34.8 & 37.9 & 34.8 & 33.0 & 50.1 & \textbf{\cellcolor{gray!20}7.5} & 72.5 & 38.8 & 50.4 & 40.9 \\
 & EBAD-V & 24.4 & 48.7 & 48.2 & 46.5 & 38.2 & 57.7 & \cellcolor{gray!20}9.2 & 75.9 & 49.7 & 57.9 & 49.7 \\
 & LGP & 38.1 & 49.8 & 50.6 & 51.1 & 35.6 & 57.6 & \cellcolor{gray!20}44.2 & 74.8 & 50.5 & 58.2 & 51.8 \\
\midrule
\multirow{5}{*}{\textbf{Mask R-CNN (Swin)}} & \textbf{FS-V (Ours)} & 18.6 & 21.2 & \textbf{21.0} & \textbf{19.2} & \textbf{18.0} & \underline{31.2} & \textbf{15.4} & \textbf{53.0} & \cellcolor{gray!20}15.1 & \underline{27.3} & \textbf{25.0} \\
 & TOG-V & \textbf{11.6} & \textbf{7.2} & \underline{25.6} & \underline{26.7} & \underline{19.6} & \textbf{30.8} & \underline{21.2} & \underline{61.2} & \textbf{\cellcolor{gray!20}0.3} & \textbf{26.5} & \underline{25.6} \\
 & AFOG-V & \underline{12.9} & \underline{8.1} & 27.2 & 27.8 & 21.6 & 33.2 & 23.6 & 61.4 & \textbf{\cellcolor{gray!20}0.3} & 29.5 & 27.3 \\
 & EBAD-V & 35.4 & 38.7 & 50.5 & 49.7 & 35.7 & 55.0 & 44.2 & 72.3 & \underline{\cellcolor{gray!20}10.0} & 53.5 & 48.3 \\
 & LGP & 39.9 & 48.1 & 51.3 & 51.0 & 35.9 & 55.6 & 46.1 & 73.8 & \cellcolor{gray!20}46.1 & 56.3 & 50.9 \\
\bottomrule
\end{tabular}%
}

\vspace{2.5mm}

\textbf{(c) Large Scale ($mAR_{\text{large}}$)}
\vspace{0.5mm}

\tiny
\setlength{\tabcolsep}{2.5pt}
\resizebox{0.65\textwidth}{!}{%
\begin{tabular}{llccccccccccl}
\toprule
\textbf{Target Model} & & \rotatebox{90}{F-RCNN} & \rotatebox{90}{M-RCNN} & \rotatebox{90}{FCOS} & \rotatebox{90}{Sparse R-CNN} & \rotatebox{90}{YOLOv3} & \rotatebox{90}{YOLOX} & \rotatebox{90}{DETR} & \rotatebox{90}{DINO} & \rotatebox{90}{M-RCNN} & \rotatebox{90}{M-RCNN} & \textbf{Black-Box} \\
\textbf{Backbone} & & \rotatebox{90}{R50} & \rotatebox{90}{Conv-B} & \rotatebox{90}{R50} & \rotatebox{90}{R101} & \rotatebox{90}{DN53} & \rotatebox{90}{CSP-L} & \rotatebox{90}{R50} & \rotatebox{90}{Swin-L} & \rotatebox{90}{Swin-B} & \rotatebox{90}{ViT-B} & \textbf{Mean} \\
\midrule
\rowcolor{gray!12} \textbf{Clean Performance} & & 64.8 & 72.9 & 76.1 & 80.6 & 58.5 & 76.6 & 80.3 & 91.7 & 73.8 & 77.1 & - \\
\midrule
\textbf{Surrogate Model} & \textbf{Attack} \\
\midrule
\multirow{5}{*}{\textbf{Faster R-CNN}} & \textbf{FS-V (Ours)} & \cellcolor{gray!20}16.2 & 44.4 & 36.6 & \textbf{38.2} & \textbf{31.7} & 59.1 & 32.0 & \textbf{85.2} & \textbf{37.6} & \textbf{46.7} & \textbf{45.7} \\
 & TOG-V & \underline{\cellcolor{gray!20}1.5} & \underline{37.2} & \underline{34.3} & 41.2 & \underline{43.3} & \underline{58.5} & \underline{20.1} & \underline{87.2} & 42.8 & \underline{56.0} & 46.7 \\
 & AFOG-V & \textbf{\cellcolor{gray!20}1.4} & \textbf{36.3} & \textbf{33.0} & \underline{40.2} & 43.6 & \textbf{57.1} & \textbf{19.2} & 87.9 & \underline{42.2} & 57.7 & \underline{46.4} \\
 & EBAD-V & \cellcolor{gray!20}4.8 & 54.4 & 53.3 & 56.3 & 49.6 & 66.6 & 31.0 & 89.3 & 56.0 & 66.5 & 58.1 \\
 & LGP & \cellcolor{gray!20}39.3 & 57.8 & 60.0 & 61.8 & 46.9 & 68.0 & 58.7 & 87.9 & 59.0 & 67.1 & 63.0 \\
\midrule
\multirow{5}{*}{\textbf{YOLOv3}} & \textbf{FS-V (Ours)} & \textbf{20.7} & \textbf{34.4} & \textbf{42.2} & \textbf{41.7} & \cellcolor{gray!20}22.2 & \textbf{56.6} & \textbf{35.5} & \textbf{85.5} & \textbf{32.4} & \textbf{50.2} & \textbf{44.4} \\
 & TOG-V & \underline{38.0} & 45.3 & \underline{53.9} & \underline{56.7} & \underline{\cellcolor{gray!20}0.2} & \underline{59.9} & \underline{52.2} & 87.2 & \underline{48.8} & \underline{57.9} & \underline{55.5} \\
 & AFOG-V & 38.8 & \underline{44.8} & 55.3 & 58.1 & \textbf{\cellcolor{gray!20}0.1} & 60.4 & 53.9 & \underline{87.1} & 49.4 & 59.8 & 56.4 \\
 & EBAD-V & 48.2 & 59.4 & 65.8 & 68.5 & \cellcolor{gray!20}2.7 & 69.5 & 63.3 & 88.8 & 60.4 & 68.1 & 65.8 \\
 & LGP & 49.0 & 59.1 & 63.8 & 64.6 & \cellcolor{gray!20}47.0 & 67.3 & 62.4 & 89.0 & 59.8 & 70.7 & 65.1 \\
\midrule
\multirow{5}{*}{\textbf{DETR}} & \textbf{FS-V (Ours)} & \textbf{12.3} & \textbf{33.1} & \textbf{29.9} & \textbf{33.9} & \textbf{27.5} & \textbf{53.3} & \cellcolor{gray!20}23.8 & \textbf{86.1} & \textbf{34.2} & \textbf{48.6} & \textbf{39.9} \\
 & TOG-V & \underline{31.3} & \underline{52.6} & \underline{57.3} & 58.8 & 48.6 & \underline{66.2} & \cellcolor{gray!20}21.5 & 88.6 & \underline{55.6} & \underline{65.0} & \underline{58.2} \\
 & AFOG-V & 31.8 & 54.1 & 57.9 & \underline{58.1} & \underline{48.3} & 66.3 & \underline{\cellcolor{gray!20}20.1} & \underline{88.3} & 56.2 & 66.7 & 58.6 \\
 & EBAD-V & 36.0 & 62.1 & 64.2 & 64.8 & 52.2 & 70.6 & \textbf{\cellcolor{gray!20}17.6} & 89.1 & 62.7 & 70.7 & 63.6 \\
 & LGP & 49.7 & 63.5 & 66.4 & 68.4 & 50.7 & 70.7 & \cellcolor{gray!20}64.2 & 89.4 & 63.4 & 71.1 & 65.9 \\
\midrule
\multirow{5}{*}{\textbf{Mask R-CNN (Swin)}} & \textbf{FS-V (Ours)} & \textbf{22.1} & 24.5 & \textbf{28.0} & \textbf{25.4} & \textbf{26.9} & \textbf{38.1} & \textbf{21.3} & \textbf{71.2} & \cellcolor{gray!20}16.4 & \textbf{34.5} & \textbf{32.4} \\
 & TOG-V & \underline{26.4} & \underline{20.2} & \underline{47.7} & \underline{50.4} & \underline{35.9} & \underline{49.0} & \underline{40.5} & \underline{84.3} & \textbf{\cellcolor{gray!20}0.9} & \underline{45.3} & \underline{44.4} \\
 & AFOG-V & 27.2 & \textbf{19.6} & 48.4 & 51.5 & 37.9 & 50.3 & 41.9 & 84.7 & \underline{\cellcolor{gray!20}1.1} & 47.0 & 45.4 \\
 & EBAD-V & 49.3 & 56.5 & 67.0 & 70.1 & 51.7 & 69.9 & 65.2 & 88.6 & \cellcolor{gray!20}14.9 & 68.6 & 65.2 \\
 & LGP & 50.6 & 61.8 & 66.6 & 68.4 & 50.9 & 69.7 & 65.0 & 88.5 & \cellcolor{gray!20}58.5 & 69.3 & 65.6 \\
\bottomrule
\end{tabular}%
}
\caption{\textbf{Object Scale Sensitivity Analysis for Vanishing Attacks on Object Detection ($mAR$)}. Values represent target performance under attack across: (a) Small Scale ($mAR_{\text{small}}$), (b) Medium Scale ($mAR_{\text{medium}}$), and (c) Large Scale ($mAR_{\text{large}}$). Lower percentages denote more successful attacks. Shaded diagonal cells represent white-box settings, and the final column shows the black-box transfer mean (excluding the white-box diagonal) for each attack.}
\label{tab:vanishing_transfer_matrix_scale}
\end{table*}

\clearpage

\subsection{Appendix D: Generalization on Pascal VOC}\label{sec:app_voc}

We evaluate the generalizability of vanishing attacks across different dataset distributions. Perturbations are generated on the COCO dataset using the surrogate models and evaluated on the Pascal VOC dataset~\cite{VOC2007}. The transferability results are reported in Table~\ref{tab:vanishing_transfer_matrix_voc}. Specifically, we evaluate the same COCO-trained target detectors on Pascal VOC images, filtering the predictions to only account for the 20 Pascal VOC classes, which is possible since all VOC classes are a subset of the 80 COCO classes.

First, we observe that FS-V achieves even better transferability results comparatively on Pascal VOC. While the performance gap between FS-V and prediction-level attacks (TOG-V and AFOG-V) is already prominent on COCO, it widens significantly on Pascal VOC. For instance, when transferring from the YOLOv3 surrogate, the gap between FS-V (41.2\% mean) and TOG-V (60.6\% mean) increases to 19.4 percentage points (pp) (compared to 8.7 pp on COCO). Similarly, on the Swin-based Mask R-CNN surrogate, the gap expands to 25.5 pp (33.3\% for FS-V vs. 58.8\% for TOG-V).

Second, this generalization advantage is highlighted by the trend reversal on the Faster R-CNN surrogate. While TOG-V slightly outperformed FS-V when transferring from Faster R-CNN on the COCO dataset, FS-V out-transfers TOG-V by 7.2 pp (47.9\% vs. 55.1\% mean recall) on Pascal VOC. These results indicate that prediction-level attacks overfit not only to surrogate heads but also to the source dataset distribution, whereas FS-V's direct suppression of intermediate backbone features yields robust generalizability across different dataset domains.

\begin{table*}[t]
\centering
\scriptsize
\setlength{\tabcolsep}{3.0pt}
\resizebox{\textwidth}{!}{%
\begin{tabular}{llccccccccccl}
\toprule
\textbf{Target Model} & & \rotatebox{90}{F-RCNN} & \rotatebox{90}{M-RCNN} & \rotatebox{90}{FCOS} & \rotatebox{90}{Sparse R-CNN} & \rotatebox{90}{YOLOv3} & \rotatebox{90}{YOLOX} & \rotatebox{90}{DETR} & \rotatebox{90}{DINO} & \rotatebox{90}{M-RCNN} & \rotatebox{90}{M-RCNN} & \textbf{Black-Box} \\
\textbf{Backbone} & & \rotatebox{90}{R50} & \rotatebox{90}{Conv-B} & \rotatebox{90}{R50} & \rotatebox{90}{R101} & \rotatebox{90}{DN53} & \rotatebox{90}{CSP-L} & \rotatebox{90}{R50} & \rotatebox{90}{Swin-L} & \rotatebox{90}{Swin-B} & \rotatebox{90}{ViT-B} & \textbf{Mean} \\
\midrule
\rowcolor{gray!12} \textbf{Clean Performance} & & 64.0 & 70.5 & 72.6 & 74.7 & 60.6 & 75.7 & 75.7 & 83.2 & 70.9 & 75.8 & - \\
\midrule
\textbf{Surrogate Model} & \textbf{Attack} \\
\midrule
\multirow{4}{*}{\textbf{Faster R-CNN}} & \textbf{FS-V (Ours)} & \cellcolor{gray!20}23.8 & \textbf{47.3} & \textbf{41.2} & \textbf{44.8} & \textbf{31.3} & \textbf{59.0} & 40.2 & \textbf{77.3} & \textbf{40.2} & \textbf{50.1} & \textbf{47.9} \\
 & TOG-V & \cellcolor{gray!20}2.5 & \underline{51.6} & \underline{49.0} & \underline{52.9} & \underline{48.7} & \underline{64.2} & 31.7 & \underline{79.8} & \underline{53.4} & 65.0 & \underline{55.1} \\
 & AFOG-V & \textbf{\cellcolor{gray!20}2.4} & 53.1 & 49.4 & 52.9 & 49.8 & 64.7 & \textbf{28.6} & 80.1 & 54.5 & 66.4 & 55.5 \\
 & EBAD-V & \underline{\cellcolor{gray!20}2.5} & 51.8 & 49.5 & 53.0 & 49.0 & 64.5 & \underline{31.6} & 79.9 & 53.9 & \underline{64.9} & 55.3 \\
\midrule
\multirow{4}{*}{\textbf{YOLOv3}} & \textbf{FS-V (Ours)} & \textbf{17.4} & \textbf{33.9} & \textbf{37.1} & \textbf{40.5} & \cellcolor{gray!20}4.0 & \textbf{52.1} & \textbf{36.5} & \textbf{75.9} & \textbf{29.0} & \textbf{48.6} & \textbf{41.2} \\
 & TOG-V & 44.5 & 55.0 & 58.1 & \underline{60.9} & \cellcolor{gray!20}0.6 & \underline{64.8} & 60.0 & \underline{79.7} & \underline{55.9} & 66.2 & \underline{60.6} \\
 & AFOG-V & 45.2 & 55.2 & 58.5 & 61.5 & \textbf{\cellcolor{gray!20}0.4} & 65.1 & 60.9 & 79.8 & 56.5 & 67.0 & 61.1 \\
 & EBAD-V & \underline{44.4} & \underline{54.7} & \underline{58.1} & 61.3 & \underline{\cellcolor{gray!20}0.5} & 65.1 & \underline{60.0} & 79.7 & 55.9 & \underline{66.2} & 60.6 \\
\midrule
\multirow{4}{*}{\textbf{DETR}} & \textbf{FS-V (Ours)} & \textbf{16.6} & \textbf{35.7} & \textbf{32.9} & \textbf{39.6} & \textbf{24.3} & \textbf{52.4} & \cellcolor{gray!20}32.1 & \textbf{76.8} & \textbf{34.6} & \textbf{49.6} & \textbf{40.3} \\
 & TOG-V & 35.7 & \underline{57.9} & \underline{58.5} & \underline{60.2} & \underline{51.3} & \underline{67.3} & \cellcolor{gray!20}15.0 & \underline{80.3} & \underline{58.6} & \underline{67.8} & \underline{59.7} \\
 & AFOG-V & 36.2 & 58.1 & 59.1 & 60.5 & 51.7 & 67.3 & \underline{\cellcolor{gray!20}13.1} & 80.6 & 59.2 & 68.9 & 60.2 \\
 & EBAD-V & \underline{33.3} & 59.0 & 58.6 & 60.5 & 51.4 & 68.0 & \textbf{\cellcolor{gray!20}11.1} & 80.7 & 59.6 & 68.6 & 60.0 \\
\midrule
\multirow{4}{*}{\textbf{Mask R-CNN (Swin)}} & \textbf{FS-V (Ours)} & \textbf{25.3} & \textbf{28.5} & \textbf{28.4} & \textbf{27.3} & \textbf{23.5} & \textbf{41.9} & \textbf{23.6} & \textbf{66.1} & \cellcolor{gray!20}21.1 & \textbf{35.1} & \textbf{33.3} \\
 & TOG-V & \underline{43.4} & \underline{49.0} & \underline{58.9} & 62.0 & \underline{48.6} & \underline{64.3} & \underline{60.5} & \underline{78.3} & \textbf{\cellcolor{gray!20}6.6} & \underline{64.1} & \underline{58.8} \\
 & AFOG-V & 44.5 & 50.2 & 59.8 & \underline{62.0} & 49.0 & 64.6 & 60.8 & 78.7 & \underline{\cellcolor{gray!20}6.7} & 64.9 & 59.4 \\
 & EBAD-V & 44.2 & 50.9 & 59.5 & 62.7 & 49.3 & 65.2 & 61.0 & 78.6 & \cellcolor{gray!20}7.8 & 65.1 & 59.6 \\
\bottomrule
\end{tabular}%
}
\caption{\textbf{Black-Box Transferability for Vanishing Attacks on Object Detection on VOC Dataset ($mAR$)}. Values represent target performance under attack on Pascal VOC dataset (lower percentages denote more successful attacks). The diagonal shaded cells represent white-box settings.}
\label{tab:vanishing_transfer_matrix_voc}
\end{table*}

\clearpage

\subsection{Appendix E: Qualitative Visualizations}\label{sec:app_qual}

\begin{figure*}[p]
\centering
\includegraphics[width=0.85\textwidth]{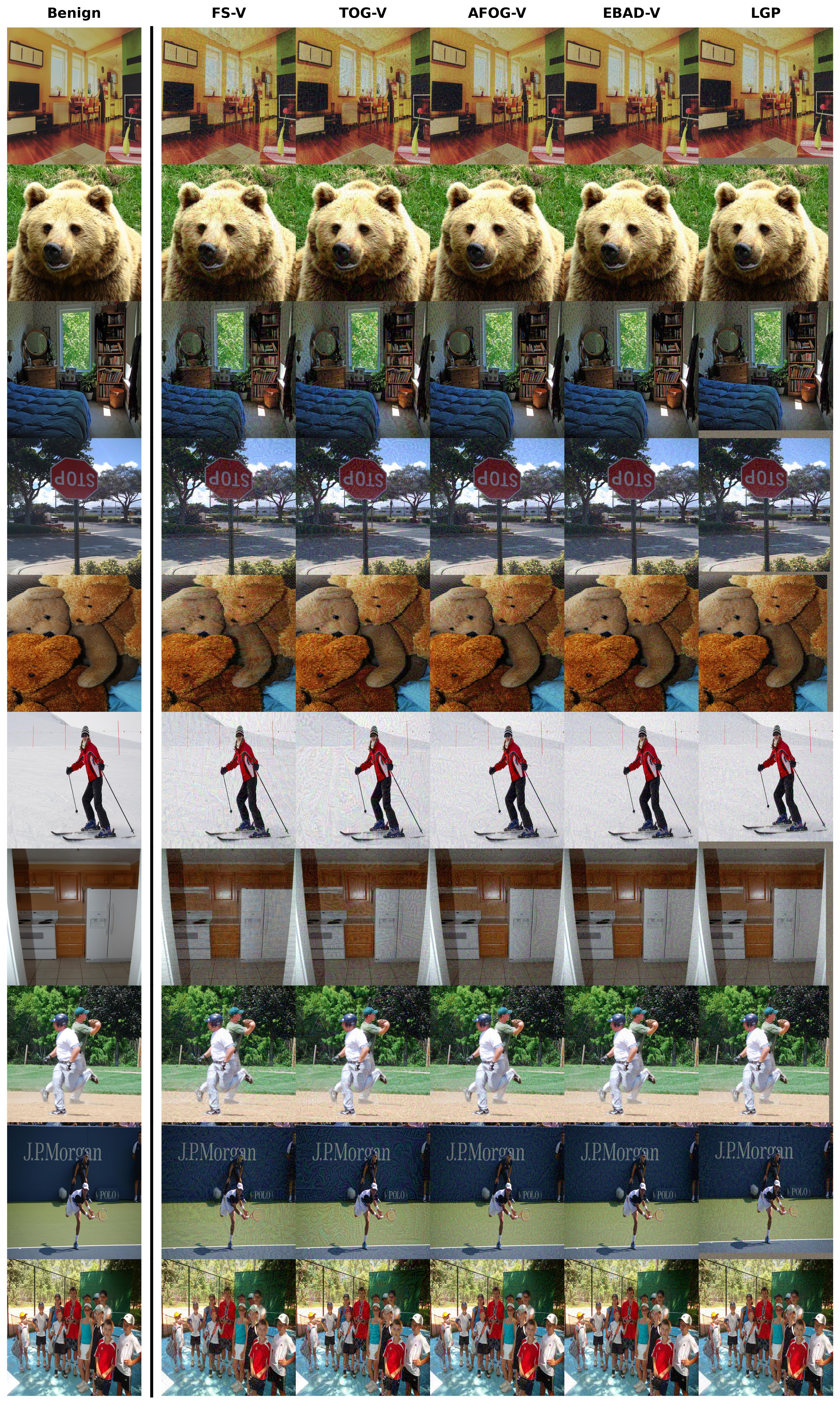}
\caption{\textbf{Qualitative Visual Comparison of Adversarial Images on DETR Surrogate}. We show ten sample images from the MS COCO dataset. The first column shows the benign (clean) images, followed by the adversarial images generated under FS-V (Ours), TOG-V, AFOG-V, EBAD-V, and LGP attacks. A vertical black line separates the benign images from the adversarial ones. All attacks are optimized under a perturbation budget of $\epsilon=16$ with $K=50$ iterations.}
\label{fig:coco_vanishing_comparison_grid}
\end{figure*}

We present a visual comparison of the benign (clean) images against the adversarial images generated by different attacks on the DETR surrogate. Figure~\ref{fig:coco_vanishing_comparison_grid} displays a grid comparison across ten sample images from the MS COCO dataset, comparing the clean images against their adversarial counterparts under FS-V (Ours), TOG-V, AFOG-V, EBAD-V, and LGP attacks. All attacks are configured under a perturbation budget of $\epsilon = 16$ with $K = 50$ iterations.

\clearpage

\subsection{Appendix F: Ablation Study}\label{sec:app_ablation}

We conduct an ablation study on the DETR surrogate to evaluate the impact of standard optimization techniques, specifically momentum and input diversity augmentations, on the performance of FS-V. The results are summarized in Table~\ref{tab:vanishing_transfer_ablation}.

The ablation highlights that standard transfer enhancement practices are critical for successful vanishing attacks. Omitting the momentum term increases the black-box mean recall from 28.1\% to 52.5\% (a 24.4 percentage points degradation). Similarly, removing stochastic augmentations causes the black-box mean recall to rise to 53.2\%. Crucially, both modifications also severely degrade white-box performance, raising surrogate recall from 15.8\% to over 45\%. While removing augmentations typically simplifies white-box optimization in classification, in feature-level detection attacks, these techniques appear crucial for smoothing the non-convex feature activation landscape, suggesting they help prevent the optimizer from becoming trapped in sub-optimal local minima.

\begin{table*}[t]
\centering
\scriptsize
\setlength{\tabcolsep}{3.0pt}
\resizebox{\textwidth}{!}{%
\begin{tabular}{llccccccccccl}
\toprule
\textbf{Target Model} & & \rotatebox{90}{F-RCNN} & \rotatebox{90}{M-RCNN} & \rotatebox{90}{FCOS} & \rotatebox{90}{Sparse R-CNN} & \rotatebox{90}{YOLOv3} & \rotatebox{90}{YOLOX} & \rotatebox{90}{DETR} & \rotatebox{90}{DINO} & \rotatebox{90}{M-RCNN} & \rotatebox{90}{M-RCNN} & \textbf{Black-Box} \\
\textbf{Backbone} & & \rotatebox{90}{R50} & \rotatebox{90}{Conv-B} & \rotatebox{90}{R50} & \rotatebox{90}{R101} & \rotatebox{90}{DN53} & \rotatebox{90}{CSP-L} & \rotatebox{90}{R50} & \rotatebox{90}{Swin-L} & \rotatebox{90}{Swin-B} & \rotatebox{90}{ViT-B} & \textbf{Mean} \\
\midrule
\rowcolor{gray!12} \textbf{Clean Performance} & & 51.7 & 59.0 & 60.1 & 61.7 & 43.0 & 62.4 & 56.1 & 77.0 & 59.2 & 63.2 & - \\
\midrule
\textbf{Surrogate Model} & \textbf{Attack} \\
\midrule
\multirow{3}{*}{\textbf{DETR}} & \textbf{FS-V (Ours)} & \textbf{8.6} & \textbf{23.2} & \textbf{20.4} & \textbf{22.2} & \textbf{16.4} & \textbf{39.2} & \textbf{\cellcolor{gray!20}15.8} & \textbf{65.0} & \textbf{23.5} & \textbf{34.5} & \textbf{28.1} \\
 & w/o Momentum & \underline{38.9} & \underline{51.1} & \underline{51.7} & \underline{52.7} & \underline{37.5} & \underline{57.2} & \underline{\cellcolor{gray!20}45.7} & \underline{74.3} & \underline{51.5} & \underline{57.6} & \underline{52.5} \\
 & w/o Augmentations & 39.7 & 52.1 & 52.7 & 53.7 & 38.2 & 57.8 & \cellcolor{gray!20}46.4 & 74.5 & 52.2 & 58.1 & 53.2 \\
\bottomrule
\end{tabular}%
}
\caption{\textbf{Ablation Study of FS-V on DETR Surrogate ($mAR$)}. We compare the standard FS-V (Ours) with its variants without momentum and without data augmentations. Values represent target performance under attack (lower percentages denote more successful attacks). Diagonal shaded cells represent white-box settings.}
\label{tab:vanishing_transfer_ablation}
\end{table*}

\clearpage

\subsection{Appendix G: Sensitivity to the Number of Iterations and Perturbation Budget}\label{sec:app_sensitivity}

We evaluate the sensitivity of FS-V to the perturbation budget $\epsilon$ (Table~\ref{tab:vanishing_transfer_sensitivity_eps}) and the optimization iteration count $K$ (Table~\ref{tab:vanishing_transfer_sensitivity_iters}), and verify its generalization under a lower budget of $\epsilon = 8$ (Table~\ref{tab:vanishing_transfer_matrix_eps8}).

First, as shown in Table~\ref{tab:vanishing_transfer_sensitivity_eps}, increasing the perturbation budget $\epsilon$ consistently improves the vanishing performance, reducing the black-box mean recall of the DETR surrogate from 55.8\% at $\epsilon = 2$ to 17.6\% at $\epsilon = 28$. This trend is expected, as a larger search space allows the optimizer to find more disruptive perturbations.

Second, Table~\ref{tab:vanishing_transfer_sensitivity_iters} demonstrates that increasing the iteration count $K$ enhances perturbation performance. However, this improvement slows down significantly: increasing iterations from $K=10$ to $K=50$ drops the black-box mean recall by 13.7 percentage points (pp) (from 41.8\% to 28.1\%), whereas further quadrupling the iterations to $K=200$ only yields an additional 2.8 pp drop (to 25.3\%). Therefore, $K=50$ serves as the optimal trade-off between attack transferability and computational efficiency.

Third, we verify our findings under a tighter perturbation budget of $\epsilon = 8$. To manage computational overhead, we evaluate two representative surrogates: YOLOv3 (representing a CNN detector with a DarkNet-53 backbone) and DETR (representing a ViT detector with a ResNet-50 backbone). As shown in Table~\ref{tab:vanishing_transfer_matrix_eps8}, our findings hold under the tighter budget: FS-V outperforms prediction-level attacks across both surrogates (e.g., yielding a black-box mean recall of 40.8\% compared to 45.8\% for TOG-V on the DETR surrogate).

\begin{table*}[t]
\centering
\scriptsize
\setlength{\tabcolsep}{3.0pt}
\resizebox{\textwidth}{!}{%
\begin{tabular}{llccccccccccl}
\toprule
\textbf{Target Model} & & \rotatebox{90}{F-RCNN} & \rotatebox{90}{M-RCNN} & \rotatebox{90}{FCOS} & \rotatebox{90}{Sparse R-CNN} & \rotatebox{90}{YOLOv3} & \rotatebox{90}{YOLOX} & \rotatebox{90}{DETR} & \rotatebox{90}{DINO} & \rotatebox{90}{M-RCNN} & \rotatebox{90}{M-RCNN} & \textbf{Black-Box} \\
\textbf{Backbone} & & \rotatebox{90}{R50} & \rotatebox{90}{Conv-B} & \rotatebox{90}{R50} & \rotatebox{90}{R101} & \rotatebox{90}{DN53} & \rotatebox{90}{CSP-L} & \rotatebox{90}{R50} & \rotatebox{90}{Swin-L} & \rotatebox{90}{Swin-B} & \rotatebox{90}{ViT-B} & \textbf{Mean} \\
\midrule
\rowcolor{gray!12} \textbf{Clean Performance} & & 51.7 & 59.0 & 60.1 & 61.7 & 43.0 & 62.4 & 56.1 & 77.0 & 59.2 & 63.2 & - \\
\midrule
\textbf{Surrogate Model} & \textbf{Size $\epsilon$} \\
\midrule
\multirow{8}{*}{\textbf{DETR}} & $\epsilon = 2$ & 43.5 & 54.6 & 55.5 & 56.8 & 39.4 & 59.8 & \cellcolor{gray!20}49.3 & 76.5 & 55.3 & 60.9 & 55.8 \\
 & $\epsilon = 4$ & 34.4 & 48.2 & 49.0 & 49.1 & 35.1 & 56.0 & \cellcolor{gray!20}41.1 & 75.1 & 48.9 & 57.1 & 50.3 \\
 & $\epsilon = 8$ & 21.0 & 37.2 & 36.0 & 36.9 & 27.3 & 49.7 & \cellcolor{gray!20}29.0 & 72.2 & 37.8 & 48.8 & 40.8 \\
 & $\epsilon = 12$ & 13.3 & 29.6 & 26.6 & 28.5 & 21.2 & 44.3 & \cellcolor{gray!20}21.2 & 68.4 & 29.6 & 41.0 & 33.6 \\
 & $\epsilon = 16$ & 8.6 & 23.2 & 20.4 & 22.2 & 16.4 & 39.2 & \cellcolor{gray!20}15.8 & 65.0 & 23.5 & 34.5 & 28.1 \\
 & $\epsilon = 20$ & 5.8 & 18.5 & 15.8 & 17.7 & 13.1 & 34.0 & \cellcolor{gray!20}12.2 & 61.4 & 19.1 & 28.5 & 23.8 \\
 & $\epsilon = 24$ & \underline{4.3} & \underline{14.8} & \underline{12.8} & \underline{14.4} & \underline{10.6} & \underline{29.5} & \underline{\cellcolor{gray!20}9.7} & \underline{57.9} & \underline{15.2} & \underline{23.4} & \underline{20.3} \\
 & $\epsilon = 28$ & \textbf{3.2} & \textbf{12.1} & \textbf{10.3} & \textbf{11.9} & \textbf{8.7} & \textbf{25.6} & \textbf{\cellcolor{gray!20}7.7} & \textbf{54.6} & \textbf{12.8} & \textbf{19.4} & \textbf{17.6} \\
\bottomrule
\end{tabular}%
}
\caption{\textbf{Sensitivity to Perturbation Budget $\epsilon$ ($mAR$)}. Target performance under attack using different perturbation budgets $\epsilon$ with DETR surrogate model (lower percentages denote more successful attacks). Diagonal shaded cells represent white-box settings.}
\label{tab:vanishing_transfer_sensitivity_eps}
\end{table*}

\begin{table*}[t]
\centering
\scriptsize
\setlength{\tabcolsep}{3.0pt}
\resizebox{\textwidth}{!}{%
\begin{tabular}{llccccccccccl}
\toprule
\textbf{Target Model} & & \rotatebox{90}{F-RCNN} & \rotatebox{90}{M-RCNN} & \rotatebox{90}{FCOS} & \rotatebox{90}{Sparse R-CNN} & \rotatebox{90}{YOLOv3} & \rotatebox{90}{YOLOX} & \rotatebox{90}{DETR} & \rotatebox{90}{DINO} & \rotatebox{90}{M-RCNN} & \rotatebox{90}{M-RCNN} & \textbf{Black-Box} \\
\textbf{Backbone} & & \rotatebox{90}{R50} & \rotatebox{90}{Conv-B} & \rotatebox{90}{R50} & \rotatebox{90}{R101} & \rotatebox{90}{DN53} & \rotatebox{90}{CSP-L} & \rotatebox{90}{R50} & \rotatebox{90}{Swin-L} & \rotatebox{90}{Swin-B} & \rotatebox{90}{ViT-B} & \textbf{Mean} \\
\midrule
\rowcolor{gray!12} \textbf{Clean Performance} & & 51.7 & 59.0 & 60.1 & 61.7 & 43.0 & 62.4 & 56.1 & 77.0 & 59.2 & 63.2 & - \\
\midrule
\textbf{Surrogate Model} & \textbf{Iterations} \\
\midrule
\multirow{8}{*}{\textbf{DETR}} & $K = 10$ & 24.1 & 38.5 & 38.5 & 39.0 & 28.0 & 49.1 & \cellcolor{gray!20}31.4 & 71.0 & 39.3 & 48.6 & 41.8 \\
 & $K = 20$ & 12.0 & 26.1 & 25.0 & 25.8 & 19.5 & 40.3 & \cellcolor{gray!20}18.9 & 65.3 & 26.5 & 36.5 & 30.8 \\
 & $K = 30$ & 10.2 & 24.3 & 22.7 & 23.7 & 18.1 & 39.6 & \cellcolor{gray!20}17.3 & 65.0 & 25.1 & 35.4 & 29.3 \\
 & $K = 50$ & 8.6 & 23.2 & 20.4 & 22.2 & 16.4 & 39.2 & \cellcolor{gray!20}15.8 & 65.0 & 23.5 & 34.5 & 28.1 \\
 & $K = 70$ & 7.9 & 22.4 & 18.7 & 21.0 & 15.4 & 38.4 & \cellcolor{gray!20}15.0 & 64.7 & 22.6 & 33.5 & 27.2 \\
 & $K = 100$ & \underline{7.2} & 21.2 & 17.5 & 20.0 & 14.2 & 37.9 & \cellcolor{gray!20}14.1 & \underline{64.4} & 21.4 & 32.5 & 26.3 \\
 & $K = 150$ & \textbf{6.8} & \underline{20.4} & \underline{16.5} & \underline{19.2} & \underline{13.4} & \underline{37.7} & \underline{\cellcolor{gray!20}13.5} & \underline{64.4} & \underline{20.3} & \underline{31.9} & \underline{25.6} \\
 & $K = 200$ & \textbf{6.8} & \textbf{20.0} & \textbf{16.2} & \textbf{18.6} & \textbf{12.9} & \textbf{37.6} & \textbf{\cellcolor{gray!20}13.4} & \textbf{63.9} & \textbf{20.1} & \textbf{31.2} & \textbf{25.3} \\
\bottomrule
\end{tabular}%
}
\caption{\textbf{Sensitivity to Attack Iteration Count $K$ ($mAR$)}. Target performance under attack using different numbers of optimization iterations $K$ with DETR surrogate model (lower percentages denote more successful attacks). Diagonal shaded cells represent white-box settings.}
\label{tab:vanishing_transfer_sensitivity_iters}
\end{table*}

\begin{table*}[t]
\centering
\scriptsize
\setlength{\tabcolsep}{3.0pt}
\resizebox{\textwidth}{!}{%
\begin{tabular}{llccccccccccl}
\toprule
\textbf{Target Model} & & \rotatebox{90}{F-RCNN} & \rotatebox{90}{M-RCNN} & \rotatebox{90}{FCOS} & \rotatebox{90}{Sparse R-CNN} & \rotatebox{90}{YOLOv3} & \rotatebox{90}{YOLOX} & \rotatebox{90}{DETR} & \rotatebox{90}{DINO} & \rotatebox{90}{M-RCNN} & \rotatebox{90}{M-RCNN} & \textbf{Black-Box} \\
\textbf{Backbone} & & \rotatebox{90}{R50} & \rotatebox{90}{Conv-B} & \rotatebox{90}{R50} & \rotatebox{90}{R101} & \rotatebox{90}{DN53} & \rotatebox{90}{CSP-L} & \rotatebox{90}{R50} & \rotatebox{90}{Swin-L} & \rotatebox{90}{Swin-B} & \rotatebox{90}{ViT-B} & \textbf{Mean} \\
\midrule
\rowcolor{gray!12} \textbf{Clean Performance} & & 51.7 & 59.0 & 60.1 & 61.7 & 43.0 & 62.4 & 56.1 & 77.0 & 59.2 & 63.2 & - \\
\midrule
\textbf{Surrogate Model} & \textbf{Attack} \\
\midrule
\multirow{5}{*}{\textbf{DETR}} & \textbf{FS-V (Ours)} & \textbf{21.0} & \textbf{37.2} & \textbf{36.0} & \textbf{36.9} & \textbf{27.3} & \textbf{49.7} & \cellcolor{gray!20}29.0 & \underline{72.2} & \textbf{37.8} & \textbf{48.8} & \textbf{40.8} \\
 & TOG-V & \underline{24.9} & \underline{42.2} & \underline{44.3} & \underline{43.5} & \underline{36.6} & \underline{51.2} & \cellcolor{gray!20}13.8 & \textbf{71.9} & \underline{44.5} & \underline{53.4} & \underline{45.8} \\
 & AFOG-V & 25.5 & 43.8 & 45.4 & 44.7 & 37.4 & 52.6 & \underline{\cellcolor{gray!20}13.2} & 72.8 & 46.1 & 55.0 & 47.0 \\
 & EBAD-V & 33.8 & 52.5 & 52.5 & 51.9 & 40.1 & 58.1 & \textbf{\cellcolor{gray!20}12.6} & 75.0 & 52.8 & 59.4 & 52.9 \\
 & LGP & 43.0 & 53.2 & 53.7 & 53.8 & 39.2 & 58.3 & \cellcolor{gray!20}48.2 & 74.6 & 53.2 & 59.4 & 54.3 \\
\midrule
\multirow{5}{*}{\textbf{YOLOv3}} & \textbf{FS-V (Ours)} & \textbf{24.3} & \textbf{36.0} & \textbf{39.1} & \textbf{39.7} & \cellcolor{gray!20}23.2 & \textbf{48.1} & \textbf{35.0} & \textbf{70.7} & \textbf{33.3} & \textbf{48.4} & \textbf{41.6} \\
 & TOG-V & \underline{35.1} & \underline{43.2} & \underline{46.6} & \underline{48.1} & \textbf{\cellcolor{gray!20}0.6} & \underline{51.0} & \underline{42.9} & 72.2 & \underline{44.8} & \underline{52.8} & \underline{48.5} \\
 & AFOG-V & 36.3 & 44.3 & 47.7 & 49.3 & \textbf{\cellcolor{gray!20}0.6} & 52.2 & 43.8 & 72.5 & 45.9 & 54.1 & 49.6 \\
 & EBAD-V & 42.9 & 51.8 & 54.1 & 54.5 & \underline{\cellcolor{gray!20}2.9} & 57.1 & 49.4 & 74.3 & 52.3 & 58.4 & 55.0 \\
 & LGP & 40.8 & 49.1 & 50.5 & 51.2 & \cellcolor{gray!20}35.6 & 54.0 & 46.4 & \underline{72.1} & 49.4 & 57.8 & 52.4 \\
\bottomrule
\end{tabular}%
}
\caption{\textbf{Black-Box Transferability for Vanishing Attacks on Object Detection at $\epsilon = 8$ ($mAR$)}. Values represent target performance under attack (lower percentages denote more successful attacks). The diagonal shaded cells represent white-box settings.}
\label{tab:vanishing_transfer_matrix_eps8}
\end{table*}

\clearpage

\subsection{Appendix H: Layer-Wise Sensitivity Analysis}\label{sec:app_layer}

We evaluate how targeting different stages of the surrogate backbone affects the black-box transferability of FS-V. Using the DETR surrogate model configured with a ResNet-50 backbone, we optimize perturbations by targeting intermediate activations at separate backbone stages, specifically stages C2, C3, C4, and C5. The empirical transferability results on target detectors are reported in Table~\ref{tab:detr_layer_vanishing_transfer_matrix}.

The empirical results show a consistent improvement in transferability as we target later backbone stages. Minimizing feature activations at the early C2 stage yields a weak black-box transferability, resulting in a black-box mAR of 47.5\%. Transferability improves at the C3 stage with a mAR of 39.7\%, and at the C4 stage with a mAR of 31.1\%. The deepest stage, C5, achieves the most effective transferability, yielding a black-box mAR of 28.1\% across target models.

This variation is driven by the semantic hierarchy of backbone representations. Early stages capture local features like edges and textures, whereas deeper stages encode high-level semantic abstractions representing object shapes. Suppressing these deeper activations yields perturbations that generalize better to target task heads.

\begin{table*}[t]
\centering
\scriptsize
\setlength{\tabcolsep}{3.0pt}
\resizebox{\textwidth}{!}{%
\begin{tabular}{llccccccccccl}
\toprule
\textbf{Layer} & \textbf{Model} & \textbf{F-RCNN} & \textbf{M-RCNN} & \textbf{FCOS} & \textbf{Sparse R-CNN} & \textbf{YOLOv3} & \textbf{YOLOX} & \textbf{DETR} & \textbf{DINO} & \textbf{M-RCNN} & \textbf{M-RCNN} & \textbf{Black-Box Mean} \\
 & \textbf{Backbone} & R50 & Conv-B & R50 & R101 & DN53 & CSP-L & R50 & Swin-L & Swin-B & ViT-B &  \\
\midrule
\rowcolor{gray!12} \textbf{Clean Performance} & & 51.7 & 59.0 & 60.1 & 61.7 & 43.0 & 62.4 & 56.1 & 77.0 & 59.2 & 63.2 & - \\
\midrule
\multirow{4}{*}{\textbf{DETR}} & \texttt{C2 Layer} & 36.2 & 46.1 & 47.3 & 46.3 & 34.5 & 53.4 & \cellcolor{gray!20}41.2 & 69.6 & 45.2 & 48.8 & 47.5 \\
 & \texttt{C3 Layer} & 24.0 & 39.1 & 37.1 & 36.4 & 27.7 & 48.9 & \cellcolor{gray!20}32.1 & 67.2 & 35.3 & 41.3 & 39.7 \\
 & \texttt{C4 Layer} & \underline{10.9} & \underline{28.6} & \underline{24.3} & \underline{25.7} & \underline{19.6} & \underline{43.3} & \underline{\cellcolor{gray!20}20.3} & \underline{65.6} & \underline{25.6} & \underline{35.9} & \underline{31.1} \\
 & \texttt{C5 Layer} & \textbf{8.8} & \textbf{23.5} & \textbf{20.3} & \textbf{22.0} & \textbf{16.7} & \textbf{38.9} & \textbf{\cellcolor{gray!20}15.8} & \textbf{65.1} & \textbf{23.5} & \textbf{34.5} & \textbf{28.1} \\
\bottomrule
\end{tabular}%
}
\caption{\textbf{Layer-Wise Black-Box Transferability Analysis of FS-V on DETR ($mAR$)}. Rows show feature-suppression probe run on different backbone layer outputs of the source DETR surrogate model; columns represent black-box target architectures. Diagonal shaded cells denote the white-box setting.}
\label{tab:detr_layer_vanishing_transfer_matrix}
\end{table*}

\clearpage

\subsection{Appendix I: Perceptual Quality Analysis}\label{sec:app_perceptual}

We evaluate the perceptual quality of the generated adversarial perturbations. Using the MS COCO dataset, we compute three standard metrics: the $L_\infty$ distance, the Structural Similarity Index Measure (SSIM)~\cite{ssim}, and the Learned Perceptual Image Patch Similarity (LPIPS)~\cite{LPIPS} metric. The results are summarized in Table~\ref{tab:vanishing_transfer_perceptibility}.

First, we observe that at the designated budget of $\epsilon = 16$, the perturbations are not completely imperceptible. This is to be expected because achieving complete vanishing of all object detections in dense scenes is a challenging task. Second, the results show no striking differences in perceptual quality between FS-V and the compared attacks. Across all four surrogates, all attacks yield similar SSIM scores (ranging from 0.58 to 0.63) and LPIPS scores (ranging from 0.33 to 0.45). This indicates that the superior transferability of FS-V does not come at the cost of higher visual distortion, but rather from more effective optimization of intermediate backbone activations.

\begin{table*}[t]
\centering
\scriptsize
\setlength{\tabcolsep}{8.0pt}
\begin{tabular}{llccc}
\toprule
\textbf{Surrogate Model} & \textbf{Attack} & \textbf{$L_\infty$} & \textbf{SSIM} & \textbf{LPIPS} \\
\midrule
\multirow{4}{*}{\textbf{Faster R-CNN}} & \textbf{FS-V (Ours)} & 16.0 $\pm$ 0.0 & 0.60 $\pm$ 0.12 & 0.45 $\pm$ 0.12 \\
 & TOG-V & 16.0 $\pm$ 0.0 & 0.60 $\pm$ 0.12 & 0.37 $\pm$ 0.13 \\
 & AFOG-V & 16.0 $\pm$ 0.0 & 0.62 $\pm$ 0.12 & 0.34 $\pm$ 0.13 \\
 & EBAD-V & 16.0 $\pm$ 0.0 & 0.60 $\pm$ 0.12 & 0.35 $\pm$ 0.13 \\
\midrule
\multirow{4}{*}{\textbf{YOLOv3}} & \textbf{FS-V (Ours)} & 16.0 $\pm$ 0.0 & 0.60 $\pm$ 0.12 & 0.39 $\pm$ 0.13 \\
 & TOG-V & 16.0 $\pm$ 0.0 & 0.61 $\pm$ 0.12 & 0.38 $\pm$ 0.12 \\
 & AFOG-V & 16.0 $\pm$ 0.0 & 0.63 $\pm$ 0.12 & 0.36 $\pm$ 0.13 \\
 & EBAD-V & 16.0 $\pm$ 0.0 & 0.60 $\pm$ 0.12 & 0.37 $\pm$ 0.13 \\
\midrule
\multirow{4}{*}{\textbf{DETR}} & \textbf{FS-V (Ours)} & 16.0 $\pm$ 0.0 & 0.60 $\pm$ 0.12 & 0.41 $\pm$ 0.13 \\
 & TOG-V & 16.0 $\pm$ 0.0 & 0.59 $\pm$ 0.12 & 0.38 $\pm$ 0.13 \\
 & AFOG-V & 16.0 $\pm$ 0.0 & 0.61 $\pm$ 0.12 & 0.35 $\pm$ 0.13 \\
 & EBAD-V & 16.0 $\pm$ 0.0 & 0.58 $\pm$ 0.12 & 0.36 $\pm$ 0.14 \\
\midrule
\multirow{4}{*}{\textbf{Mask R-CNN (Swin)}} & \textbf{FS-V (Ours)} & 16.0 $\pm$ 0.0 & 0.61 $\pm$ 0.12 & 0.36 $\pm$ 0.10 \\
 & TOG-V & 16.0 $\pm$ 0.0 & 0.60 $\pm$ 0.12 & 0.36 $\pm$ 0.13 \\
 & AFOG-V & 16.0 $\pm$ 0.0 & 0.61 $\pm$ 0.12 & 0.33 $\pm$ 0.12 \\
 & EBAD-V & 16.0 $\pm$ 0.0 & 0.59 $\pm$ 0.12 & 0.33 $\pm$ 0.13 \\
\bottomrule
\end{tabular}
\caption{\textbf{Adversarial Perturbation Perceptibility Analysis}. Mean $\pm$ standard deviation of various perceptibility metrics computed over adversarial images generated by different attacks on COCO dataset. Lower values for $L_\infty$ and LPIPS, and higher values for SSIM indicate less perceptible perturbations.}
\label{tab:vanishing_transfer_perceptibility}
\end{table*}

\clearpage

\subsection{Appendix J: Extended Vanishing Evaluation}\label{sec:app_vanishing_metrics}

To evaluate the vanishing objective beyond recall degradation, Table~\ref{tab:app_pertarget_vanishing_metrics} reports the Empty-Image Rate (the proportion of test images where all bounding boxes are suppressed) and the residual mean number of detections per image across all 10 victim architectures at confidence threshold $\tau=0.3$.

The results are consistent with Table~\ref{tab:vanishing_transfer_matrix}: on YOLOv3 and DETR surrogates, FS-V achieves higher Empty-Image Rates (14.5\% and 18.6\%) and fewer residual detections (3.9 and 3.0 per image) than prediction-level attacks, while TOG-V and AFOG-V perform better on Faster R-CNN.

Table~\ref{tab:app_pertarget_vanishing_metrics} also includes OSFD as an untargeted control baseline. While OSFD degrades recall by distorting features, it yields 11.9 to 28.0 detections per image and Empty-Image Rates below 2.2\%, showing that unconstrained feature distortion creates false positives rather than vanishing.

\begin{table*}[p]
\centering
\scriptsize
\setlength{\tabcolsep}{3.0pt}
\vspace{2mm}
\textbf{(a) Empty-Image Rate ($\% \uparrow$, $\tau=0.3$)}
\vspace{1mm}
\resizebox{\textwidth}{!}{%
\begin{tabular}{llccccccccccl}
\toprule
\textbf{Target Model} & & \rotatebox{90}{F-RCNN} & \rotatebox{90}{M-RCNN} & \rotatebox{90}{FCOS} & \rotatebox{90}{Sparse R-CNN} & \rotatebox{90}{YOLOv3} & \rotatebox{90}{YOLOX} & \rotatebox{90}{DETR} & \rotatebox{90}{DINO} & \rotatebox{90}{M-RCNN} & \rotatebox{90}{M-RCNN} & \textbf{Black-Box} \\
\textbf{Backbone} & & \rotatebox{90}{R50} & \rotatebox{90}{Conv-B} & \rotatebox{90}{R50} & \rotatebox{90}{R101} & \rotatebox{90}{DN53} & \rotatebox{90}{CSP-L} & \rotatebox{90}{R50} & \rotatebox{90}{Swin-L} & \rotatebox{90}{Swin-B} & \rotatebox{90}{ViT-B} & \textbf{Mean} \\
\midrule
\textbf{Surrogate Model} & \textbf{Attack} \\
\midrule
\multirow{5}{*}{\textbf{Faster R-CNN}} & \textbf{FS-V (Ours)} & \cellcolor{gray!20}27.3\% & 3.3\% & 31.6\% & 16.7\% & \textbf{21.3\%} & 4.3\% & 4.9\% & 1.7\% & 6.9\% & 2.3\% & 10.3\% \\
 & TOG-V & \cellcolor{gray!20}97.0\% & \textbf{14.9\%} & \underline{55.6\%} & \underline{32.7\%} & \underline{16.3\%} & \textbf{8.0\%} & \textbf{37.2\%} & \underline{2.0\%} & \textbf{11.8\%} & \textbf{3.2\%} & \textbf{20.2\%} \\
 & AFOG-V & \cellcolor{gray!20}95.7\% & \underline{13.0\%} & \textbf{57.9\%} & \textbf{35.6\%} & 13.0\% & \underline{7.1\%} & \underline{35.8\%} & \textbf{2.1\%} & \underline{9.3\%} & \underline{2.7\%} & \underline{19.6\%} \\
 & EBAD-V & \cellcolor{gray!20}85.5\% & 2.9\% & 24.9\% & 12.7\% & 6.6\% & 3.0\% & 14.9\% & 1.3\% & 2.3\% & 1.2\% & 7.7\% \\
\cmidrule(lr){2-13}
 & \textit{OSFD (Untargeted)} & \cellcolor{gray!20}0.0\% & 0.0\% & 0.7\% & 0.4\% & 4.0\% & 0.2\% & 0.0\% & 0.9\% & 0.0\% & 0.2\% & 0.7\% \\
\midrule
\multirow{5}{*}{\textbf{YOLOv3}} & \textbf{FS-V (Ours)} & \textbf{33.8\%} & \textbf{11.2\%} & \textbf{31.6\%} & \textbf{20.1\%} & \cellcolor{gray!20}46.3\% & \textbf{6.9\%} & \textbf{7.4\%} & \textbf{1.9\%} & \textbf{15.1\%} & \textbf{2.5\%} & \textbf{14.5\%} \\
 & TOG-V & \underline{2.8\%} & 2.3\% & \underline{17.4\%} & \underline{6.7\%} & \cellcolor{gray!20}100.0\% & \underline{5.1\%} & \underline{0.9\%} & \underline{1.8\%} & \underline{2.0\%} & \underline{1.5\%} & \underline{4.5\%} \\
 & AFOG-V & 2.5\% & \underline{2.4\%} & 16.5\% & 6.0\% & \cellcolor{gray!20}100.0\% & 4.6\% & 0.8\% & \underline{1.8\%} & 1.9\% & \underline{1.5\%} & 4.2\% \\
 & EBAD-V & 2.0\% & 1.1\% & 7.8\% & 3.5\% & \cellcolor{gray!20}96.1\% & 2.1\% & 0.6\% & 1.3\% & 0.9\% & 0.8\% & 2.2\% \\
\cmidrule(lr){2-13}
 & \textit{OSFD (Untargeted)} & 0.0\% & 0.0\% & 1.0\% & 0.1\% & \cellcolor{gray!20}1.8\% & 0.4\% & 0.0\% & 1.4\% & 0.0\% & 0.2\% & 0.3\% \\
\midrule
\multirow{5}{*}{\textbf{DETR}} & \textbf{FS-V (Ours)} & \textbf{38.2\%} & \textbf{10.2\%} & \textbf{43.5\%} & \textbf{25.5\%} & \textbf{26.1\%} & \textbf{7.9\%} & \cellcolor{gray!20}21.8\% & \textbf{2.3\%} & \textbf{10.6\%} & \textbf{3.5\%} & \textbf{18.6\%} \\
 & TOG-V & 9.1\% & \underline{3.3\%} & \underline{20.9\%} & \underline{10.4\%} & \underline{7.6\%} & \underline{3.7\%} & \cellcolor{gray!20}87.5\% & \underline{2.2\%} & \underline{2.9\%} & \underline{1.8\%} & \underline{6.9\%} \\
 & AFOG-V & \underline{9.5\%} & 2.5\% & 18.8\% & 10.3\% & 7.0\% & 3.1\% & \cellcolor{gray!20}85.8\% & 1.4\% & 1.8\% & 1.2\% & 6.2\% \\
 & EBAD-V & 4.6\% & 1.0\% & 8.8\% & 3.9\% & 4.8\% & 1.9\% & \cellcolor{gray!20}76.3\% & 1.1\% & 0.8\% & 0.7\% & 3.1\% \\
\cmidrule(lr){2-13}
 & \textit{OSFD (Untargeted)} & 0.1\% & 0.1\% & 4.0\% & 1.7\% & 10.5\% & 0.7\% & \cellcolor{gray!20}0.1\% & 1.3\% & 0.1\% & 0.7\% & 2.1\% \\
\bottomrule
\end{tabular}%
}
\vspace{4mm}
\textbf{(b) Residual Mean Detections per Image ($\downarrow$, $\tau=0.3$)}
\vspace{1mm}
\resizebox{\textwidth}{!}{%
\begin{tabular}{llccccccccccl}
\toprule
\textbf{Target Model} & & \rotatebox{90}{F-RCNN} & \rotatebox{90}{M-RCNN} & \rotatebox{90}{FCOS} & \rotatebox{90}{Sparse R-CNN} & \rotatebox{90}{YOLOv3} & \rotatebox{90}{YOLOX} & \rotatebox{90}{DETR} & \rotatebox{90}{DINO} & \rotatebox{90}{M-RCNN} & \rotatebox{90}{M-RCNN} & \textbf{Black-Box} \\
\textbf{Backbone} & & \rotatebox{90}{R50} & \rotatebox{90}{Conv-B} & \rotatebox{90}{R50} & \rotatebox{90}{R101} & \rotatebox{90}{DN53} & \rotatebox{90}{CSP-L} & \rotatebox{90}{R50} & \rotatebox{90}{Swin-L} & \rotatebox{90}{Swin-B} & \rotatebox{90}{ViT-B} & \textbf{Mean} \\
\midrule
\textbf{Surrogate Model} & \textbf{Attack} \\
\midrule
\multirow{5}{*}{\textbf{Faster R-CNN}} & \textbf{FS-V (Ours)} & \cellcolor{gray!20}3.0 & 7.0 & 1.6 & 3.0 & \textbf{2.1} & 4.7 & 9.4 & 5.6 & 5.6 & 6.2 & 5.0 \\
 & TOG-V & \cellcolor{gray!20}0.0 & \textbf{3.0} & \underline{0.7} & \textbf{1.1} & \underline{2.6} & \textbf{3.2} & \textbf{1.4} & \textbf{4.7} & \textbf{3.4} & \textbf{4.9} & \textbf{2.8} \\
 & AFOG-V & \cellcolor{gray!20}0.1 & \textbf{3.0} & \textbf{0.6} & \textbf{1.1} & \underline{2.6} & \underline{3.4} & \underline{1.6} & \underline{4.9} & \underline{3.5} & \underline{5.3} & \underline{2.9} \\
 & EBAD-V & \cellcolor{gray!20}0.4 & \underline{6.1} & 1.7 & \underline{2.6} & 3.7 & 4.8 & 3.3 & 5.7 & 6.5 & 6.9 & 4.6 \\
\cmidrule(lr){2-13}
 & \textit{OSFD (Untargeted)} & \cellcolor{gray!20}33.4 & 26.8 & 9.2 & 14.4 & 6.3 & 12.5 & 45.5 & 9.1 & 25.6 & 14.3 & 18.2 \\
\midrule
\multirow{5}{*}{\textbf{YOLOv3}} & \textbf{FS-V (Ours)} & \textbf{2.0} & \textbf{4.1} & \textbf{1.4} & \textbf{2.5} & \cellcolor{gray!20}1.0 & \textbf{3.6} & \textbf{7.2} & \textbf{5.0} & \textbf{3.3} & \textbf{5.5} & \textbf{3.9} \\
 & TOG-V & \underline{5.6} & \underline{6.2} & \underline{2.0} & \underline{3.8} & \cellcolor{gray!20}0.0 & \underline{4.1} & \underline{11.1} & \underline{5.3} & \underline{6.5} & \underline{6.1} & \underline{5.6} \\
 & AFOG-V & 5.9 & 6.5 & 2.2 & 4.0 & \cellcolor{gray!20}0.0 & 4.2 & 11.7 & 5.5 & 6.7 & 6.4 & 5.9 \\
 & EBAD-V & 7.1 & 8.3 & 3.2 & 5.3 & \cellcolor{gray!20}0.1 & 5.4 & 13.7 & 6.2 & 8.4 & 7.6 & 7.2 \\
\cmidrule(lr){2-13}
 & \textit{OSFD (Untargeted)} & 44.8 & 36.9 & 9.0 & 21.5 & \cellcolor{gray!20}10.2 & 16.8 & 62.5 & 9.9 & 35.4 & 15.5 & 28.0 \\
\midrule
\multirow{5}{*}{\textbf{DETR}} & \textbf{FS-V (Ours)} & \textbf{1.5} & \textbf{3.8} & \textbf{1.0} & \textbf{1.7} & \textbf{1.6} & \textbf{3.5} & \cellcolor{gray!20}4.1 & \textbf{4.9} & \textbf{3.7} & \textbf{4.9} & \textbf{3.0} \\
 & TOG-V & \underline{2.5} & \underline{5.3} & \underline{1.7} & \underline{2.3} & \underline{3.0} & \underline{4.2} & \cellcolor{gray!20}0.2 & \textbf{4.9} & \underline{5.6} & \underline{6.0} & \underline{3.9} \\
 & AFOG-V & 2.9 & \underline{5.3} & \underline{1.7} & \underline{2.3} & 3.2 & \underline{4.2} & \cellcolor{gray!20}0.3 & \underline{5.2} & 5.7 & 6.1 & 4.1 \\
 & EBAD-V & 4.5 & 8.6 & 2.9 & 4.4 & 4.2 & 5.8 & \cellcolor{gray!20}1.9 & 6.3 & 8.8 & 8.0 & 5.9 \\
\cmidrule(lr){2-13}
 & \textit{OSFD (Untargeted)} & 19.7 & 19.2 & 6.8 & 11.4 & 3.8 & 9.7 & \cellcolor{gray!20}35.6 & 8.2 & 17.4 & 10.5 & 11.9 \\
\bottomrule
\end{tabular}%
}
\caption{\textbf{Per-Target Black-Box Vanishing Metrics on MS COCO ($\tau=0.3$)}. We report: (a) Empty-Image Rate ($\%$, higher denotes more successful vanishing) and (b) Mean residual detections per image (lower denotes fewer spurious false alarms) across 10 unseen victim detector architectures. Shaded diagonal cells denote white-box evaluations, and the final column shows the black-box transfer mean (excluding the white-box diagonal). Best black-box results among vanishing attacks are \textbf{bolded}, and second-best are \underline{underlined}. OSFD is reported below the dashed line as an untargeted feature-distortion baseline.}
\label{tab:app_pertarget_vanishing_metrics}
\end{table*}

\clearpage

\subsection{Appendix K: Extended Surrogate Transferability Matrix}\label{sec:app_tog_surrogates}

For completeness, Table~\ref{tab:app_fsv_vs_tog_extended} presents the complete 10-surrogate by 10-target black-box transferability matrix ($mAR$) for both FS-V (Ours) and the baseline prediction-level attack TOG-V.

Across the 10 surrogate architectures, FS-V achieves lower residual black-box $mAR$ on 7 out of the 10 surrogates, including Vision Transformer surrogates such as Swin-B Mask R-CNN (25.3\% vs. 27.1\%) and ViTDet (26.7\% vs. 43.2\%), as well as one-stage and query-based convolutional detectors such as YOLOv3 (30.1\% vs. 38.8\%), Sparse R-CNN (32.9\% vs. 45.0\%), and DETR (28.1\% vs. 38.6\%). Conversely, TOG-V demonstrates lower residual recall when optimized on Faster R-CNN (31.2\% vs. 34.2\%), YOLOX (44.0\% vs. 46.3\%), and DINO (44.5\% vs. 49.2\%). In white-box settings (shaded diagonal cells), TOG-V achieves lower recall across all surrogates by directly suppressing classification logits, while FS-V optimizes representations without access to task heads.

\begin{table*}[p]
\centering
\scriptsize
\setlength{\tabcolsep}{3.0pt}
\resizebox{\textwidth}{!}{%
\begin{tabular}{lllccccccccccl}
\toprule
\textbf{Target Model} & & & \rotatebox{90}{F-RCNN} & \rotatebox{90}{M-RCNN} & \rotatebox{90}{FCOS} & \rotatebox{90}{Sparse R-CNN} & \rotatebox{90}{YOLOv3} & \rotatebox{90}{YOLOX} & \rotatebox{90}{DETR} & \rotatebox{90}{DINO} & \rotatebox{90}{M-RCNN} & \rotatebox{90}{M-RCNN} & \textbf{Black-Box} \\
\textbf{Backbone} & & & \rotatebox{90}{R50} & \rotatebox{90}{Conv-B} & \rotatebox{90}{R50} & \rotatebox{90}{R101} & \rotatebox{90}{DN53} & \rotatebox{90}{CSP-L} & \rotatebox{90}{R50} & \rotatebox{90}{Swin-L} & \rotatebox{90}{Swin-B} & \rotatebox{90}{ViT-B} & \textbf{Mean} \\
\midrule
\rowcolor{gray!12} \textbf{Clean Performance} & & & 51.7 & 59.0 & 60.1 & 61.7 & 43.0 & 62.4 & 56.1 & 77.0 & 59.2 & 63.2 & - \\
\midrule
\textbf{Surrogate Model} & \textbf{Backbone} & \textbf{Attack} \\
\midrule
\multirow{2}{*}{\textbf{Faster R-CNN}} & \multirow{2}{*}{R50} & \textbf{FS-V (Ours)} & \cellcolor{gray!20}13.7 & 33.3 & 27.3 & 27.9 & \textbf{20.7} & 45.1 & 23.3 & \textbf{65.9} & 28.3 & \textbf{35.9} & 34.2 \\
 & & TOG-V & \textbf{\cellcolor{gray!20}0.9} & \textbf{23.9} & \textbf{21.5} & \textbf{23.9} & 27.6 & \textbf{40.2} & \textbf{11.8} & 65.9 & \textbf{27.2} & 39.2 & \textbf{31.2} \\
\midrule
\multirow{2}{*}{\textbf{ConvNeXt}} & \multirow{2}{*}{Conv-B} & \textbf{FS-V (Ours)} & \textbf{19.9} & \cellcolor{gray!20}15.2 & \textbf{32.3} & \textbf{28.6} & \textbf{23.2} & \textbf{40.5} & \textbf{25.3} & \textbf{62.5} & \textbf{23.8} & \textbf{33.6} & \textbf{32.2} \\
 & & TOG-V & 25.1 & \textbf{\cellcolor{gray!20}1.4} & 39.4 & 39.6 & 31.1 & 44.5 & 34.2 & 65.7 & 30.2 & 44.5 & 39.4 \\
\midrule
\multirow{2}{*}{\textbf{FCOS}} & \multirow{2}{*}{R50} & \textbf{FS-V (Ours)} & \textbf{20.4} & \textbf{38.0} & \cellcolor{gray!20}31.2 & \textbf{33.5} & \textbf{23.2} & \textbf{48.2} & \textbf{29.7} & \textbf{67.4} & \textbf{31.7} & \textbf{38.5} & \textbf{36.7} \\
 & & TOG-V & 25.0 & 39.8 & \textbf{\cellcolor{gray!20}14.2} & 40.0 & 33.3 & 50.9 & 34.3 & 69.6 & 41.8 & 49.7 & 42.7 \\
\midrule
\multirow{2}{*}{\textbf{Sparse R-CNN}} & \multirow{2}{*}{R101} & \textbf{FS-V (Ours)} & \textbf{14.4} & \textbf{31.1} & \textbf{26.4} & \cellcolor{gray!20}23.5 & \textbf{21.8} & \textbf{45.2} & \textbf{24.6} & \textbf{66.1} & \textbf{28.9} & \textbf{37.7} & \textbf{32.9} \\
 & & TOG-V & 28.3 & 43.5 & 42.8 & \textbf{\cellcolor{gray!20}14.1} & 35.1 & 52.1 & 36.0 & 70.4 & 45.1 & 51.8 & 45.0 \\
\midrule
\multirow{2}{*}{\textbf{YOLOv3}} & \multirow{2}{*}{DN53} & \textbf{FS-V (Ours)} & \textbf{12.9} & \textbf{23.2} & \textbf{25.8} & \textbf{26.9} & \cellcolor{gray!20}12.4 & \textbf{39.8} & \textbf{22.8} & \textbf{63.6} & \textbf{20.0} & \textbf{35.8} & \textbf{30.1} \\
 & & TOG-V & 25.2 & 31.6 & 36.7 & 37.3 & \textbf{\cellcolor{gray!20}0.2} & 42.8 & 32.7 & 66.8 & 33.5 & 42.9 & 38.8 \\
\midrule
\multirow{2}{*}{\textbf{YOLOX}} & \multirow{2}{*}{CSP-L} & \textbf{FS-V (Ours)} & 36.5 & 47.4 & 47.0 & 47.1 & \textbf{29.2} & \cellcolor{gray!20}50.6 & 41.3 & 71.2 & 45.7 & 51.0 & 46.3 \\
 & & TOG-V & \textbf{31.7} & \textbf{40.4} & \textbf{44.3} & \textbf{45.4} & 33.5 & \textbf{\cellcolor{gray!20}7.7} & \textbf{38.8} & \textbf{69.7} & \textbf{42.1} & \textbf{50.5} & \textbf{44.0} \\
\midrule
\multirow{2}{*}{\textbf{DETR}} & \multirow{2}{*}{R50} & \textbf{FS-V (Ours)} & \textbf{8.6} & \textbf{23.2} & \textbf{20.4} & \textbf{22.2} & \textbf{16.4} & \textbf{39.2} & \cellcolor{gray!20}15.8 & \textbf{65.0} & \textbf{23.5} & \textbf{34.5} & \textbf{28.1} \\
 & & TOG-V & 17.3 & 33.8 & 35.7 & 34.1 & 31.7 & 46.0 & \textbf{\cellcolor{gray!20}9.8} & 67.3 & 36.3 & 45.5 & 38.6 \\
\midrule
\multirow{2}{*}{\textbf{DINO}} & \multirow{2}{*}{Swin-L} & \textbf{FS-V (Ours)} & 42.6 & 49.6 & 52.5 & 53.0 & 38.6 & 55.5 & 47.7 & \cellcolor{gray!20}67.9 & 49.1 & 54.6 & 49.2 \\
 & & TOG-V & \textbf{36.6} & \textbf{42.7} & \textbf{48.8} & \textbf{48.7} & \textbf{36.2} & \textbf{52.7} & \textbf{43.0} & \textbf{\cellcolor{gray!20}16.5} & \textbf{40.6} & \textbf{51.6} & \textbf{44.5} \\
\midrule
\multirow{2}{*}{\textbf{Mask R-CNN (Swin)}} & \multirow{2}{*}{Swin-B} & \textbf{FS-V (Ours)} & 18.8 & 21.3 & \textbf{21.7} & \textbf{20.0} & \textbf{18.8} & \textbf{30.9} & \textbf{15.5} & \textbf{53.0} & \cellcolor{gray!20}15.5 & \textbf{27.5} & \textbf{25.3} \\
 & & TOG-V & \textbf{14.3} & \textbf{10.6} & 28.0 & 28.5 & 21.7 & 31.5 & 23.1 & 58.1 & \textbf{\cellcolor{gray!20}0.4} & 27.9 & 27.1 \\
\midrule
\multirow{2}{*}{\textbf{ViTDet}} & \multirow{2}{*}{ViT-B} & \textbf{FS-V (Ours)} & \textbf{16.0} & \textbf{21.3} & \textbf{25.4} & \textbf{22.5} & \textbf{20.3} & \textbf{36.8} & \textbf{19.4} & \textbf{57.9} & \textbf{20.8} & \cellcolor{gray!20}14.6 & \textbf{26.7} \\
 & & TOG-V & 31.6 & 39.0 & 44.2 & 44.3 & 33.7 & 49.4 & 39.5 & 67.9 & 39.6 & \textbf{\cellcolor{gray!20}0.0} & 43.2 \\
\bottomrule
\end{tabular}%
}
\caption{\textbf{Surrogate-Wise Black-Box Transferability Comparison Between FS-V (Ours) and TOG-V across All 10 Surrogates ($mAR$)}. Values represent target performance under attack (lower percentages denote more successful attacks). Shaded diagonal cells denote white-box evaluations, and the final column shows the black-box transfer mean (excluding the white-box diagonal). Best transfer performance between the two attacks for each cell is indicated in bold.}
\label{tab:app_fsv_vs_tog_extended}
\end{table*}

\end{document}